\documentclass[sigconf,nonacm,balance=false]{aamas}

\usepackage{balance} 
\usepackage{afterpage}
\usepackage{placeins} 
\usepackage{graphicx} 
\usepackage{amsfonts}
\usepackage{amsthm}
\usepackage[linesnumbered]{algorithm2e}
\usepackage{xspace}

\usepackage[inline,shortlabels]{enumitem}
\usepackage{multirow}
\usepackage{todonotes}
\usepackage{xcolor}
\usepackage{verbatimbox}
\usepackage{tikz}
\usepackage{gnuplot-lua-tikz}
\usetikzlibrary{arrows,automata,calc,arrows.meta}
\tikzset{%
    nonfinal/.style={%
        draw,rectangle,rounded corners,inner sep=2pt,minimum size=2.8ex
    }
}
\tikzset{%
    final/.style={%
        draw,rectangle,rounded corners,double,inner sep=2pt,minimum size=2.8ex
    }
}

\usepackage[font=small]{caption}
\setcopyright{none}

\title{Guiding the Blind: Planning with Non-de\-ter\-min\-is\-tic Actions\\ without State Observability}

\newif\ifinline%
\inlinetrue%
\inlinefalse%

\author{Erika \'Abrah\'am}
\affiliation{
  \institution{RWTH Aachen University}
  \city{Aachen}
  \country{Germany}}
\email{abraham@cs.rwth-aache.de}

\author{Pedro R. D'Argenio and Raul Fervari}
\affiliation{
  \institution{Universidad Nacional de Córdoba -- CONICET}
  \city{Córdoba}
  \country{Argentina}}
\email{$\{$pedro.dargenio,rfervari$\}$@unc.edu.ar}

\author{Agust\'in Viglianco}
\affiliation{
  \institution{Universidad Nacional de Córdoba}
  \city{Córdoba}
  \country{Argentina}}
\email{aviglianco@mi.unc.edu.ar}

\author{Eshita Zaman}
\affiliation{
  \institution{Utah Valley University}
  \city{Orem}
  \country{USA}}
\email{eshita.zaman@uvu.edu}

\begin{abstract}
  We consider an agent who acts autonomously in a finite-state system, executing actions to change the system's state. Starting in a unique initial state, the task of the agent is to execute a sequence of actions, such that the system reaches some goal state. We assume that (i) the agent knows a truthful model of the system, but (ii) actions might have non-deterministic effects, and (iii) the agent
  does not have the possibility to observe the successor states of executed actions.
  We seek for a prescription for the agent that, under all circumstances, assures termination in a goal state.

 Traditional plans offering a single action sequence or state-dependent decisions are of limited applicability in this context. In this paper, we propose a generalized notion of plans, provide a method for their construction, and evaluate it experimentally.
\end{abstract}


\newtheorem{definition}{Definition}
\newtheorem{example}{Example}
\newtheorem{proposition}{Proposition}

\newtheorem{lemma}{Lemma}
\newtheorem{theorem}{Theorem}
\newcommand{\first}{\textit{first}}
\newcommand{\last}{\textit{last}}
\newcommand{\nfa}{\mathcal{N}}
\newcommand{\dfa}{\mathcal{D}}
\newcommand{\N}{\mathbb{N}}
\newcommand{\Npos}{\N_{>0}}
\newcommand{\lang}{\mathcal{L}}

\newcommand{\suchthat}{\,|\,}
\newcommand{\plan}{\mathcal{P}}

\newcommand{\sinit}{s_{\mathit{init}}}

\newcommand{\prodelem}[1]{#1_{\scriptscriptstyle\times}}
\newcommand{\sinitprod}{s_{\mathit{init}{\scriptscriptstyle\times}}}

\newcommand{\Pone}{\ensuremath{\mathit{P1}}\xspace}
\newcommand{\Ptwo}{\ensuremath{\mathit{P2}}\xspace}

\newcommand{\prefixes}{\ensuremath{\mathit{Pref}}}

\newcommand{\closure}{\mathit{cl}}
\newcommand{\closurealg}{\texttt{\bfseries{cl}}}

\newcommand{\sccin}{\ensuremath{\mathit{In}}}
\newcommand{\sccout}{\ensuremath{\mathit{Out}}}

\newcommand{\scc}{\ensuremath{\mathit{scc}}}

\newcommand{\Fzero}{\ensuremath{\mathit{F0}}\xspace}
\newcommand{\Fone}{\ensuremath{\mathit{F1}}\xspace}
\newcommand{\Ftwo}{\ensuremath{\mathit{F2}}\xspace}
\newcommand{\Fthree}{\ensuremath{\mathit{F3}}\xspace}

\newcommand{\IGNORE}[1]{}

\begin{document}

\setlength{\itemsep}{-0.4ex}

\maketitle

\pagestyle{fancy}
\fancyhead{}
\thispagestyle{fancy}
\hypersetup{pdfcreator={LaTeX with hyperref}}

\section{Introduction}
\label{sec:intro}

In this paper we address the \emph{planning problem}~\cite{GNT04}, which asks for advising an agent which actions to execute in a system in order to bring it from an initial state into a goal state with certain properties.

Mainstream \emph{conformant} approaches~\cite{SmithW98,CimattiR00} aim at the synthesis of a plan being a single finite sequence of actions  - which we call a \emph{word} - that is executable \cite{bedrax-weiss*:executable} and whose execution transforms the system into a targeted goal state, without the need to make observations during execution.
While conformant approaches do not require the ability of the agent to observe the intermediate states during execution, if actions might have non-deterministic effects, then conformant plans oftentimes do not exist.

In contrast, in \emph{contingent} 
planning~\cite{PetrickB02,HoffmannB05,BonetG11,MaliahKS21} 
the agent has the possibility to test the current state during execution and use some predefined \emph{strategy} or \emph{policy} to chose the next action depending on the observed value.
Contingent approaches have been proposed for planning under full or partial observability \cite{ritanen:observability2012,fadnis*:observability,lefebvre*:shallow} of the system state during execution. Also actions having non-deterministic effects have been addressed under full observability \cite{chen*:nondet21} as well as partial information \cite{blondin:phd}.
While these approaches are more powerful and well applicable also in the presence of actions with non-deterministic effects, they require the agent to be able to (at least partially) observe the current system state. 
This also relates to the idea of partial observability in hidden Markov models (HMM)~\cite{Rabiner89} and POMDPs~\cite{KaelblingLC98}, when we abstract probabilistic decisions into non-deterministic choices.

Other approaches investigating plan synthesis from different perspectives include~\cite{CalvaneseMPS16} in the context of knowledge and action bases, and \cite{KamaleKV21} assuming relaxed specifications, to name a few.

In this paper, we consider finite-state systems in the challenging setting where actions might have \emph{non-deterministic effects} and, in addition, the agent has \emph{no possibility to observe the current system state}.
Consequently, after executing an action, the agent in general cannot be certain about the successor state, even not the fact whether the goal has already been reached.
%
%
The only assumption we make is that, given a set of actions from which at least one is executable, the agent is able to execute one.

While several planning techniques have been proposed in the literature to solve related problems, none of them targets the planning problem considered here.
Non-determinism limits the applicability of conformant planning and the absence of observations hinders the constructions of more elaborate contingent planning strategies.

In traditional planning, a plan is a single word, either precomputed in the conformant case or iteratively determined using runtime observations in contingent planning.
In contrast, in this work we introduce a novel notion of a plan: instead of a single word, we consider prescriptions provided as a \emph{set of words}, which can be viewed as a form of \emph{knowledge compilation}~\cite{SK96,CD97,Geffner04}, where prescription information is compressed into a compact representation for later use. We will use the name ``plan'' for this generalized notion, but we emphasize that our definition of a plan is different from what it is usual in the literature, being either a word or a policy, while in our case it is a \emph{set} of words.

If executable, each word in such a plan achieves the goal. The agent can start executing any of the words in a plan. Having executed a prefix, if the next action is not executable then the agent can switch to any other word with the same prefix to adapt to non-deterministic effects. As long as the executed actions are a prefix of some word in the plan we assure that the plan always contains a word with that prefix followed by an executable action, assuring progress and - under mild conditions - termination in a goal state.

Thus, our planning proposal is more flexible than conformant approaches, permitting adjustments whenever particular actions fail, yet being more static than contingent planning where branching is driven by observations.
Additionally, one may consider our setting to be related to 
the notion of \emph{robust plans}~\cite{ChrpaGP20}, in which the system attempts to avoid dead-ends. 
Regarding the notions of executability~\cite{CimattiPRT03}, each word in a plan is weakly executable (at least one execution follows the prescription and leads to a goal state) and the plan itself with its execution mechanism assures - under some mild fairness conditions - strong executability (the plan is always executable and each possible execution leads to a goal state),
hence yielding a strong cyclic solution in the sense of~\cite{CimattiPRT03}.
Interestingly, strong executability has also been studied in \emph{epistemic logic} for formalizing an agent’s ability to achieve a goal~\cite{DemriF23}.



\noindent In summary, our main contributions are the following:
\begin{enumerate}[nosep]
  \setlength{\itemsep}{0ex}
\item We propose a novel notion of plans for non-deterministic actions without state observations. 
\item We present an algorithm for the synthesis of such plans.
\item We formalize mild fairness conditions that are sufficient to assure the termination of all plan executions.
\item We offer a publicly accessible implementation of our algorithm, provide experimental results, and evaluate those.
\end{enumerate}

\noindent {\bf \emph{Motivating example.}}\quad 
This example concerns a two-dimensional robotic arm with two joints, which is why it is called Arm2D2 (Fig.~\ref{fig:robotic-arm}). The problem is that Arm2D2 has been used so extensively that its joint servomotors have lost precision.  Normally each step of rotation would move 5 degrees clockwise or counterclockwise as requested, but in the current situation rotation is imprecise and may also go one degree further or one degree shorter. Thus, continuous use of Arm2D2 may cause the controller to lose track of the arm's actual position.
The objective of the problem is to obtain a plan, if possible, that locates the gripper of Arm2D2 somewhere in a goal area, given that the initial position is known.

\newsavebox{\roboticarm}
\begin{lrbox}{\roboticarm}
  \begin{minipage}{12.3em}\scriptsize\tt
  \begin{tabbing}
    XX\= \kill
    module Arm2D2\\[1ex]
    \>// base joint actual angle\\
    \>x1 : [0..180] ;\\
    \>// elbow joint actual angle\\
    \>x2 : [-120..120] ;\\[1ex]
    \>// clockwise rotation of base joint\\
    \>[cr1] (x1 <  4) -> (x1' = 0) ;\\
    \>[cr1] (x1 >= 4) -> (x1' = x1 - 4) ;\\
    \>[cr1] (x1 >= 5) -> (x1' = x1 - 5) ;\\
    \>[cr1] (x1 >= 6) -> (x1' = x1 - 6) ;\\
    \>...\\[1ex]
    endmodule
  \end{tabbing}
  \end{minipage}
\end{lrbox}

\begin{figure}

\begin{tikzpicture}[
    scale=0.55,
    line cap=round,
    line join=round
]

\coordinate (J1) at (0,0.8);      
\coordinate (J2) at (-1.5,3.2);   
\coordinate (J3) at (1.2,4.2);    

\draw[thick]
    (-4.6,-0.05) -- (2.5,-0.05);


\path[
    draw=black,
    thick,
    fill=gray!10
]
    (1.138,4.72)
    -- (1.972,4.875)
    -- (2.015,4.76)
    -- (1.115,4.43)
    -- cycle;

\path[
    draw=black,
    thick,
    fill=gray!10
]
    (1.478,3.78)
    -- (1.285,3.97)
    -- (2.185,4.3)
    -- (2.228,4.185)
    -- cycle;

\path[
    draw=black,
    thick,
    fill=gray!10
]
    (0.922,4.64)
    -- (1.138,4.72)
    -- (1.478,3.78)
    -- (1.268,3.7)
    -- (1.038,4.14)
    -- cycle;

\path[
    draw=black,
    thick,
    fill=gray!15
]
    (-1.4,2.95)
    -- (-1.6,3.45)
    -- (1.09,4.41)
    .. controls (1.42,4.52) and (1.58,4.13) .. (1.31,3.99)
    -- cycle;


%
\path[
    draw=black,
    thick,
    fill=gray!15
]
    (-1.74,3.06)
    .. controls (-1.89,3.4) and (-1.5,3.625) .. (-1.26,3.34)
    -- (0.27,0.97)
    -- (-0.27,0.63)
    -- cycle;

\draw[thick, fill=white]
    (J2) circle (0.22);

\path[
    draw=black,
    thick,
    fill=gray!20
]
    (-0.70,-0.05)
    -- (-0.33,0.85)
    .. controls (-0.18,1.2) and (0.18,1.2) .. (0.33,0.85)
    -- (0.70,-0.05)
    -- cycle;

\draw[thick, fill=white]
    (J1) circle (0.23);


\fill [gray!20, rounded corners=8, draw]
  (-4.5,0.2)
  -- (-4.5,2)
  -- (-2.3,2)
  -- (-2.3,0.2)
  -- cycle;

\node (GR1) at (-3.4,1.4) {goal};
\node (GR2) at (-3.4,0.8) {area};


\node (CODE) at (6.8,2.6) {\usebox{\roboticarm}};

\end{tikzpicture}

\vspace*{-2ex}
\caption{Arm2D2: a graphic representation of the setting (left) and a (partial) description of the model (right).}\label{fig:robotic-arm}
\vspace*{1ex}
\end{figure}

The model of Arm2D2 represented in a PRISM-like language~\cite{KwiatkowskaNP11} is shown in the right-hand side of Fig.~\ref{fig:robotic-arm}.  Arm2D2 has two variables that account for the actual current angle position of each joint, and can be controlled with four different actions: two to rotate clockwise, respectively counterclockwise, the base joint and two similar actions for the rotation of the elbow joint (the moves of wrist and grip are not considered).  In particular the figure shows the clockwise movement of the base joint controlled by action \texttt{cr1}. This action is supposed to rotate the arm exactly 5 degrees reducing the value of variable \texttt{x1} by 5 degrees, but it may also rotate one degree less or one more, reducing \texttt{x1} by 4 or 6 respectively. Therefore, if there is enough room, then action \texttt{cr1} has a non-deterministic outcome, leading to one of three possible different states.

We model three different versions. In the first one, action \texttt{cr1} has no effect once it reaches the minimum allowed rotation (modeled by transition ``{\tt\small [cr1] (x1<4) -> (x1'=0);}''). In the second one, action \texttt{cr1} is not realizable if it needs to go beyond the limit (the said transition is replaced by ``{\tt\small [cr1] (0<x1 \&\& x1<4) -> (x1'=0);}''). The last one is just like the second one extended with a new action \texttt{cr1\_bk} revealing that rotation through \texttt{cr1} reached the limit (requiring a new transition ``{\tt\small [cr1\_bk] (x1=0) -> (x1'=0);}'').  This is similar for the other control actions.

Each of the three models present different situations. The first model, though heavily non-deterministic, still allows for linear plans in some cases (e.g., for positions close to limits, by rotating both joins the minimum number steps that guarantee positioning the servomotors at the limit, and rotate back the required number of steps to guarantee the desired location).
In general, the other two models do not admit linear plans unless the goal area is close to the initial state or wide enough.
It is more difficult to derive plans for the second model and fairness may be required when possible.  The third model allows similar tricks as for the first model using our novel notion of a plan.


\noindent {\bf \emph{Outline.}}\quad
We recall preliminaries on finite automata in Sec.~\ref{sec:prelim} and present our novel notion of plans
in Sec.~\ref{sec:plans}.  We propose an algorithm for the synthesis of such plans in Sec.~\ref{sec:synthesis} and discuss termination issues in Sec.~\ref{sec:loop}.  We present experimental results in Sec.~\ref{sec:experimental} and conclude the paper in Sec.~\ref{sec:conc}. 
Omitted proofs are included in App.~\ref{sec:proofs}. 

\section{Preliminaries}
\label{sec:prelim}

Let $\N$ denote the set of all natural numbers including $0$, and let $\Npos=\N\setminus\{0\}$. For a set $S$, let $2^S$ denote the set of all subsets of $S$. 
We will formalize plans as languages.

\begin{definition}[Words]
Let $\Sigma$ be a finite set of \emph{letters}. A \emph{(finite) word over $\Sigma$} is a sequence $a_1\ldots a_n$ for some $n\in\N$ such that $a_i\in\Sigma$ for all $i\in\{1,\ldots,n\}$; the \emph{empty word} with $n=0$ is denoted $\epsilon$. Let $\first(w)$ be the first letter of $w=a_1\ldots a_n$, which is $a_1$ for $n>0$ and $\epsilon$ for $n=0$; $\last(w)$ is defined analogously as $a_n$ resp. $\epsilon$. A \emph{prefix} of $w=a_1\ldots a_n$ is a word $w'=a_1\ldots a_k$ with $k\leq n$ for some $k\in\N$; we use $w'\leq w$ to denote this fact, and $w'<w$ if additionally $k<n$. By $\Sigma^*$ we denote the set of all words over $\Sigma$ (including $\epsilon$), and call every subset of it a \emph{language over $\Sigma$.} For a language $\lang$ over $\Sigma$, let $\prefixes(\lang)$ be the set of all prefixes (including $\epsilon$) of all words in $\lang$.
\end{definition}

Sometimes we use regular expressions to specify (regular) languages, for example $(a+b)c^*$ to specify $\{a,ac,acc,\ldots,b,bc,bcc,\ldots\}$. We will model the systems in which the agent acts, as well as plans for them, using non-deterministic finite automata.

\begin{definition}[NFA syntax]
  \label{def:nfa_syntax}
  \ifinline
\else 
  A \emph{non-deterministic finite automaton (NFA)} is a tuple $\nfa=(S,\sinit,\Sigma,\delta,F)$ with
  \begin{itemize}
  \item a finite non-empty set $S$ of \emph{states} and an \emph{initial state} $\sinit\in S$,
  \item a finite set $\Sigma$ of letters called \emph{actions}, 
  \item a \emph{transition relation} $\delta\subseteq S\times \Sigma\times S$, and
  \item a set $F\subseteq S$ of \emph{final} (also called \emph{accepting}) \emph{states}.
  \end{itemize}
  \fi 
  For an NFA $\nfa=(S,\sinit,\Sigma,\delta,F)$ we overload notation and define $\delta(s,a)=\{s'\in S\suchthat (s,a,s')\in\delta\}$, $\delta^*(s,\epsilon)=\{s\}$, and $\delta^*(s,wa)=\cup_{s'\in\delta^*(s,w)} \delta(s',a)$ for all $s\in S$, $w\in\Sigma^*$, and $a\in\Sigma$. We extend these notions also to sets $\delta(S',a)=\cup_{s\in S'}\delta(s,a)$ and $\delta^*(S',w)=\cup_{s\in S'}\delta^*(s,w)$ for all $S'\subseteq S$, $a\in\Sigma$, and $w\in\Sigma^*$.
Moreover, let $\delta(s)=\{a\in\Sigma\suchthat\delta(s,a)\not=\emptyset\}$ be the set of \emph{actions available at $s$}.
\end{definition}


\begin{definition}[NFA semantics]
\label{def:nfa_semantics}
Let $\nfa=(S,\sinit,\Sigma,\delta,F)$ be an NFA.
A state \emph{$s'\,{\in}\, S$ is reachable from $s\in S$ in $\nfa$} iff $s'\in\allowbreak\delta^*(s,w)$ for some $w\,{\in}\,\Sigma^*$. A state \emph{$s'\in S$ is reachable in $\nfa$} iff $s'$ is reachable from $\sinit$ in $\nfa$. 
For $s'\,{\in}\,\delta^*(s,w)$ we also say that we can reach $s'$ from $s$ in $\nfa$ by \emph{executing} $w$, and call any $s_0a_1s_1\ldots$ with $s_0=\sinit$, $s_i\in S$, $a_i\in \Sigma$, and $s_{i}\in\allowbreak \delta(s_{i-1},a_i)$ for all $i\,{\in}\,\Npos$ a (finite or infinite) \emph{execution in $\nfa$}.
\\
\indent A word \emph{$w\in\Sigma^*$ is executable from $s\in S$ in $\nfa$} iff $\delta^*(s,w)\not=\emptyset$;
\emph{$w\in\Sigma^*$ is executable in $\nfa$} iff it is executable from $\sinit$ in $\nfa$.
\\
\indent A word \emph{$w\in\Sigma^*$ is acceptable from $s\in S$ in $\nfa$} iff $\delta^*(s,w)\cap F\not=\emptyset$; \emph{$w\in\Sigma^*$ is acceptable in $\nfa$} iff it is acceptable from $\sinit$ in $\nfa$.
The \emph{language of $\nfa$} is the set $\lang(\nfa)$ of all words that are acceptable in $\nfa$.
\end{definition}

It is well-known that each NFA can be transformed into a deterministic model with the same language.

\begin{definition}[DFA]
  A \emph{deterministic finite automaton (DFA)} is an NFA $\dfa=(S,\sinit,\Sigma,\delta,F)$ such that $|\delta(s,a)|=1$  for all $s\in S$ and $a\in\Sigma$. 
  For $s\in S$, $a\in A$, and $w\in\Sigma^*$, we also write $\delta(s,a)=s'$ for $\delta(s,a)=\{s'\}$, and analogously $\delta^*(s,w)=s'$ for $\delta^*(s,w)=\{s'\}$.
\end{definition} 

\begin{definition}[NFA determinization]
  \label{def:dfa}
  Assume an NFA $\nfa=(S,\sinit,\Sigma,\delta,F)$. The \emph{determinization of $\nfa$} is defined to be the DFA $\dfa=(\hat{S},\hat{s}_{\mathit{init}},\Sigma,\hat{\delta},\hat{F})$ with
  \ifinline
\else 
  \begin{itemize}
  \item $\hat{S}=2^S$,\quad $\hat{s}_{\mathit{init}}=\{\sinit\}$,\quad $\hat{F}=\{\hat{s}\in \hat{S}\suchthat \hat{s}\cap F\not=\emptyset\}$, and
  \item $\hat{\delta}(\hat{s},a)=\cup_{s\in\hat{s}}\delta(s,a)$ for all $\hat{s}\in\hat{S}$ and $a\in\Sigma$.
  \end{itemize}
  \fi 
\end{definition}

\noindent Note that an NFA and its determinization have the same language~\cite{HopcroftMU2007}.

\newcommand{\lemmadetA}{  Let $\nfa$ be an NFA and let $\dfa$ be its determinization as in Def.~\ref{def:dfa}. Then for each $w\in\Sigma^*$, $\hat{\delta}^*(\hat{s}_{\mathit{init}},w)=\delta^*(\sinit,w)$.}

\begin{lemma}
  \label{lemma:detA}
  \lemmadetA
\end{lemma}


\noindent To compute plans, we will also need to compose NFAs.

\begin{definition}[NFA composition]
\label{def:comp}
  Let $\nfa_i=(S_i,s_{\mathit{init},i},\Sigma,\delta_i,F_i)$, $i\in\{1,2\}$, be two NFAs. We define their \emph{composition} $\nfa_1\times\nfa_2$ to be the NFA $\nfa=(S,\sinit,\Sigma,\delta,F)$ with
  \ifinline
\else 
  \begin{itemize}
  \item $S=S_1\times S_2$,\quad $\sinit=(s_{\mathit{init},1},s_{\mathit{init},2})$,\quad $F=F_1\times F_2$, and
  \item $\delta=\{((s_1,s_2),a,(s_1',s_2'))\in S\times\Sigma\times S\suchthat (s_1,a,s_1')\in\delta_1\wedge (s_2,a,s_2')\in\delta_2\}$.
  \end{itemize}
  \fi 
\end{definition}

A composition's language is the intersection of the languages of the composed NFAs, i.e., $\lang ( \nfa_1\times\nfa_2 ) = \lang (\nfa_1)\cap\lang(\nfa_2)$~\cite{HopcroftMU2007}.



\begin{example}\label{ex:Arm2D2}
As a running example we will use the NFA shown in Fig.~\ref{fig:nfa}~a), having the language $(a+ab+c)(ab)^*$. 
%
Its determinization is depicted in Fig. \ref{fig:nfa} b). The composition of the NFAs in Fig. \ref{fig:nfa} a) and c) is the NFA in Fig. \ref{fig:nfa}~d) (the decoration $\overline{S}_F$ in the picture should be ignored at this point, it will become relevant only later).
%
\end{example}

\section{Plans and their usage}
\label{sec:plans}

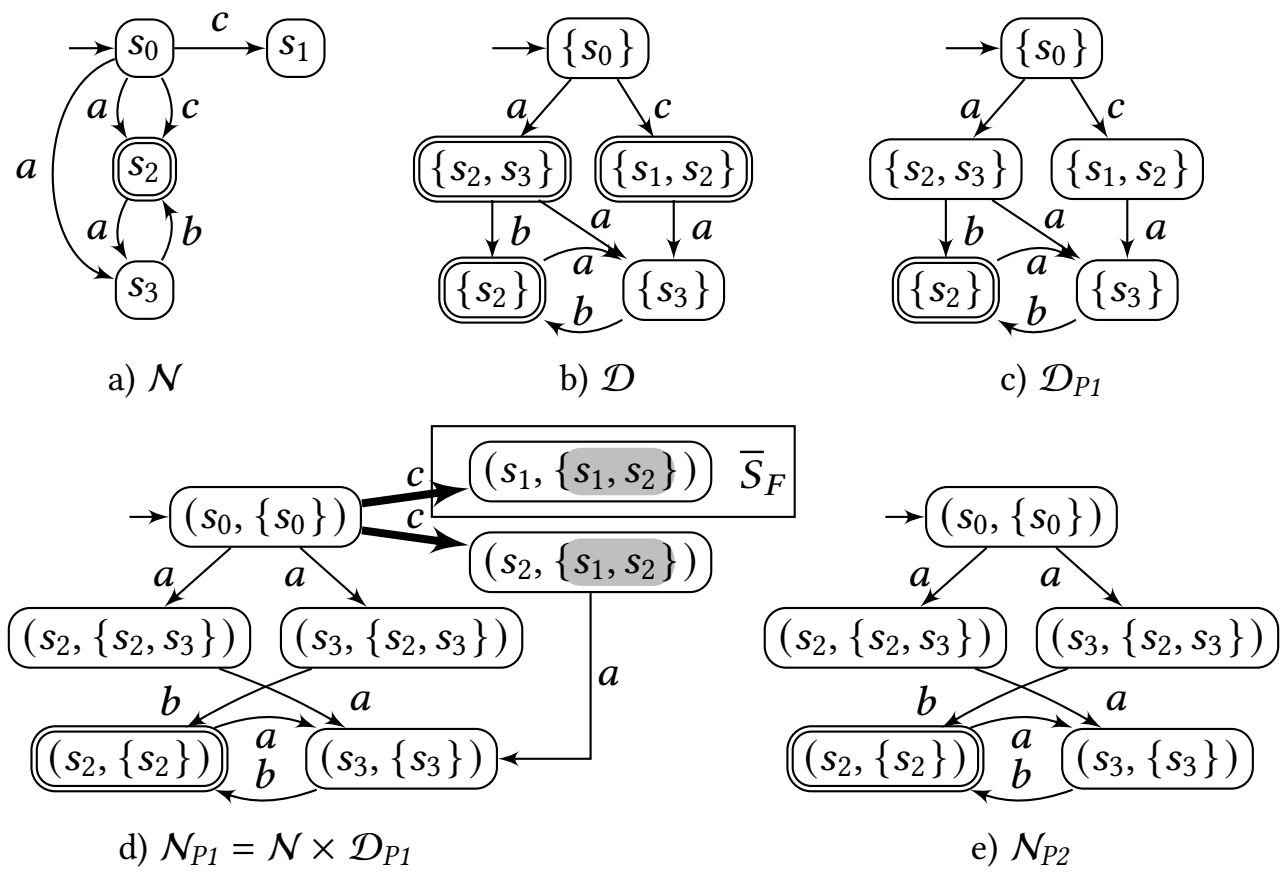
\begin{figure}[t]
  \begin{center}
    \begin{tikzpicture}[font=\small]
      \begin{scope}
        \node at (0,-2.2) {\footnotesize a) $\nfa$};
        \node[nonfinal] (s0) at (0,0) {$s_0$};
        \node[nonfinal] (s1) at (1,0) {$s_1$};
        \node[final] (s2) at (0,-0.8) {$s_2$};
        \node[nonfinal] (s3) at (0,-1.6) {$s_3$};
        \draw[-latex'] (s0) -- node[above]{$c$} (s1);
        \draw[-latex'] (s0) edge[bend right=30] node[left]{$a$\!} (s2);
        \draw[-latex'] (s0) edge[bend left=30] node[right]{\!$c$} (s2);
        \draw[-latex'] (s2) edge[bend right=30] node[left]{$a$\!} (s3);
        \draw[-latex'] (s3) edge[bend right=30] node[right]{\!$b$} (s2);
        \draw[-latex'] (s0) edge[bend right=70] node[left]{\!$a$} (s3);
        \draw[-latex'] (-0.5,0) -- (s0);
      \end{scope}

      \begin{scope}[xshift=3cm]
        \node at (0,-2.2) {\footnotesize b) $\dfa$};
      \node[nonfinal] (s0) at (0,0) {$\{s_0\}$};
      \node[final] (s23) at (-0.7,-0.8) {$\{s_2,s_3\}$};
      \node[final] (s12) at (0.5,-0.8) {$\{s_1,s_2\}$};
      \node[final] (s2) at (-0.7,-1.6) {$\{s_2\}$};
      \node[nonfinal] (s3) at (0.5,-1.6) {$\{s_3\}$};
      \draw[-latex'] (s0) -- node[right]{$c$} (s12);
      \draw[-latex'] (s0) -- node[left]{$a$} (s23);
      \draw[-latex'] (s12) -- node[right]{$a$} (s3);
      \draw[-latex'] (s23) -- node[right,xshift=-2pt,yshift=2pt]{$a$} (s3);
      \draw[-latex'] (s23) -- node[right]{$b$} (s2);
      \draw[-latex'] (s2) edge[bend left=30] node[below,yshift=2pt]{$a$} (s3);
      \draw[-latex'] (s3) edge[bend left=30] node[above,yshift=-2pt]{$b$} (s2);
      \draw[-latex'] (-0.7,0) -- (s0);
      \end{scope}

      \begin{scope}[xshift=6cm]
        \node at (0,-2.2) {\footnotesize c) $\dfa_{\Pone}$};
      \node[nonfinal] (s0) at (0,0) {$\{s_0\}$};
      \node[nonfinal] (s23) at (-0.7,-0.8) {$\{s_2,s_3\}$};
      \node[nonfinal] (s12) at (0.5,-0.8) {$\{s_1,s_2\}$};
      \node[final] (s2) at (-0.7,-1.6) {$\{s_2\}$};
      \node[nonfinal] (s3) at (0.5,-1.6) {$\{s_3\}$};
      \draw[-latex'] (s0) -- node[right]{$c$} (s12);
      \draw[-latex'] (s0) -- node[left]{$a$} (s23);
      \draw[-latex'] (s12) -- node[right]{$a$} (s3);
      \draw[-latex'] (s23) -- node[right,xshift=-2pt,yshift=2pt]{$a$} (s3);
      \draw[-latex'] (s23) -- node[right]{$b$} (s2);
      \draw[-latex'] (s2) edge[bend left=30] node[below,yshift=2pt]{$a$} (s3);
      \draw[-latex'] (s3) edge[bend left=30] node[above,yshift=-2pt]{$b$} (s2);
      \draw[-latex'] (-0.7,0) -- (s0);
      \end{scope}

      \begin{scope}[xshift=0.8cm,yshift=-3.1cm]
        \draw[color=black!25,fill=black!25,rectangle,rounded corners] (1.95,0.15) rectangle (2.7,0.45);
        \draw[color=black!25,fill=black!25,rectangle,rounded corners] (1.95,-0.15) rectangle (2.7,-0.45);
        \node at (0,-2.2) {\footnotesize d) $\nfa_{\Pone}=\nfa\times\dfa_{\Pone}$};
        \node[nonfinal] (s0) at (0,0) {$(s_0,\{s_0\})$};
        \node[nonfinal] (s112) at (2.15,0.3) {$(s_1,\{s_1,s_2\})$};
        \node[nonfinal] (s212) at (2.15,-0.3) {$(s_2,\{s_1,s_2\})$};
        \node[nonfinal] (s223) at (-0.9,-0.8) {$(s_2,\{s_2,s_3\})$};
        \node[nonfinal] (s323) at (0.9,-0.8) {$(s_3,\{s_2,s_3\})$};
      \node[final] (s2) at (-0.9,-1.6) {$(s_2,\{s_2\})$};
      \node[nonfinal] (s3) at (0.9,-1.6) {$(s_3,\{s_3\})$};
      \draw[-latex'] (s0) -- node[left,xshift=-1pt]{$a$} (s223);
      \draw[-latex'] (s0) -- node[left,xshift=-2pt,yshift=0pt]{$a$} (s323);
      \draw[-latex',line width=1.5pt] (s0) -- node[above,yshift=-2pt]{$c$} (s112);
      \draw[-latex',line width=1.5pt] (s0) -- node[above,yshift=-2pt]{$c$} (s212);
      \draw[-latex'] (s323) edge[bend right=5] node[left,xshift=-9pt,yshift=-1pt]{$b$} (s2);
      \draw[-latex'] (s223) edge[bend left=5] node[right,xshift=9pt,yshift=-1pt]{$a$} (s3);
      \draw[-latex'] (s2) edge[bend left=20] node[below,yshift=1pt]{$a$} (s3);
      \draw[-latex'] (s3) edge[bend left=20] node[above,yshift=-1pt]{$b$} (s2);
      \draw[-latex'] (s212) -- node[right,xshift=-2pt,yshift=0pt]{$a$}  (2.15,-1.6) -- (s3);
      \draw[-latex'] (-0.9,0) -- (s0);

      \draw (1.1,0.0)--(3.5,0.0)--(3.5,0.6)--(1.1,0.6)--cycle;
      \node at (3.3,0.3) {$\overline{S}_F$};

      \end{scope}

      \begin{scope}[xshift=5.8cm,yshift=-3.1cm]
        \node at (0,-2.2) {\footnotesize e) $\nfa_{\Ptwo}$};
        \node[nonfinal] (s0) at (0,0) {$(s_0,\{s_0\})$};
        \node[nonfinal] (s223) at (-0.9,-0.8) {$(s_2,\{s_2,s_3\})$};
        \node[nonfinal] (s323) at (0.9,-0.8) {$(s_3,\{s_2,s_3\})$};
      \node[final] (s2) at (-0.9,-1.6) {$(s_2,\{s_2\})$};
      \node[nonfinal] (s3) at (0.9,-1.6) {$(s_3,\{s_3\})$};
      \draw[-latex'] (s0) -- node[left,xshift=-1pt]{$a$} (s223);
      \draw[-latex'] (s0) -- node[left,xshift=-2pt,yshift=0pt]{$a$} (s323);
      \draw[-latex'] (s323) edge[bend right=5] node[left,xshift=-9pt,yshift=-1pt]{$b$} (s2);
      \draw[-latex'] (s223) edge[bend left=5] node[right,xshift=9pt,yshift=-1pt]{$a$} (s3);
      \draw[-latex'] (s2) edge[bend left=20] node[below,yshift=1pt]{$a$} (s3);
      \draw[-latex'] (s3) edge[bend left=20] node[above,yshift=-1pt]{$b$} (s2);
      \draw[-latex'] (-0.9,0) -- (s0);
      \end{scope}

    \end{tikzpicture}
  \end{center}
  \vspace*{-2ex}
  \caption{Example computation (reachable fragments only; in DFAs, all missing transitions lead to the non-final $\emptyset$ state). a) An NFA $\nfa$ with a double-framed single final state. b) The determinization of $\nfa$. c) The \Pone-determinization of $\nfa$. d) The composition of $\nfa$ and its \Pone-determinization. e) The \Ptwo-restriction of $\nfa$.}
  \label{fig:nfa}
  \vspace*{1ex}
\end{figure}

We consider the following problem: starting in the initial state of an NFA, we seek for a prescription (in the following called a \emph{plan}) which actions to execute by an agent in order to reach a final state.

For DFAs, the problem is easy to solve: if there exists an action sequence whose execution leads from the initial to a final state, then we can identify such a word by a simple graph search, and
each execution of that word will lead to the same final state.

However, the problem is more complex for NFAs, where actions might have non-deterministic effects, which the agent cannot influence. Furthermore, the agent might not have the ability to observe the current system state, for example if it does not have appropriate sensors or sufficient computational resources. In such a setting, in general the agent even might not know which actions are currently available for execution, nor whether the system is currently in a final state and thus the execution can be stopped.

In this work, we assume that the agent knows the NFA in which the execution takes place, but it cannot make \emph{any} observations about the current system state. Instead, we assume that during execution, a plan tells the agent which actions (potentially including stopping) to consider after an already executed action sequence, such that (i) there is always at least one executable action within each such set, (ii) stopping is never offered in a non-final state, and (iii) under some mild fairness conditions, the execution always stops after a finite number of steps in a final state.

Since the plan's suggestion always includes at least one executable action, the agent could try to execute the suggested actions in some order, where non-available actions observably fail, until the execution of an action from the set succeeds. However, to obtain strong guarantees, we assume that the agent does not make use of the information about which actions failed (as it could accidentally always start with an available action). Based on this intuition, we follow the abstract view that the agent passes the set of offered actions to the system and the system executes an available action from that set. Afterwards, the agent can observe the executed action, but not its (potentially non-deterministically chosen) successor state.

We formalize plans as sets of words, with the intuition that after executing an action sequence $w$, the agent considers stopping if $w$ is in the plan. In addition, the agent considers performing all actions $a$ for which $wa$ is the prefix of some word in the plan.
To guarantee that the execution always stops at a final state, plans need to satisfy two criteria: \Pone below assures that the full execution of any word from the plan ends in a final state (and thus the agent can stop its execution), and \Ptwo assures that as long as the agent executes prefixes of words from the plan, the execution can always be continued this way until a word from the plan is fully executed.

\begin{definition}[Plan]
  \label{def:plan}
  Assume an NFA $\nfa$. A \emph{plan for $\nfa$} is a non-empty $\plan\subseteq\lang(\nfa)$ that satisfies the following two conditions:
  \begin{enumerate}
  \item[\Pone] For all $w\in\plan$ it holds true that $\delta^*(\sinit,w)\subseteq F$.
  \item[\Ptwo] For each $w\in\prefixes(\plan)$ and each $s\in \delta^*(\sinit,w)$ there is $w'\in\Sigma^*$ with $ww'\in\plan$ and  $\delta^*(s,w')\not=\emptyset$.
  \end{enumerate}
\end{definition}

Note the requirement $\plan\subseteq\lang(\nfa)$, i.e., each word in $\plan$ is executable in $\nfa$, implying $\delta^*(\sinit,w)\not=\emptyset$ for any $w\in\prefixes(\plan)$. Note furthermore that for $w\in\plan$, condition \Ptwo is satisfied with $w'=\epsilon$.

\begin{example}
From the language $(a+ab+c)(ab)^*$ of the NFA $\nfa$ in Fig. \ref{fig:nfa} a), the word $c$ cannot be included in any plan for $\nfa$, due to condition \Pone: $s_1\in\delta^*(s_0,c)$ but $s_1$ is not final.  The word $cab$ can neither be part of a plan for $\nfa$, because it violates condition \Ptwo with its prefix $c$ and $s_1\in\delta^*(s_0,c)$. The (with respect to inclusion) minimal resp. maximal plans for $\nfa$ are $ab+aab$ resp. $(ab+aab)(ab)^*$.
\end{example}

In the deterministic case, a DFA $\dfa$ has a plan iff its language is non-empty: any non-empty $\plan\subseteq\lang(\dfa)$ is a plan for $\dfa$.
However, not all NFAs with a non-empty language have a plan; in Fig. \ref{fig:nfa}~a), removing the transition from $s_3$ to $s_2$ with label $b$ gives us an example. However, if a plan exists and is known to the agent, then the agent can safely guide the execution to reach a final state, even without the ability to observe the visited states, i.e., without knowing the outcomes of non-deterministic choices.

The procedure to do so is formalized in Algorithm \ref{alg:exec}, taking as input an NFA $\nfa_0$ and a plan $\plan_0$ for $\nfa_0$. Starting in the initial state $s=\sinit$ with plan $\plan=\plan_0$, in Line \ref{line:sigmaprime} the agent collects all actions that are compatible with $\plan$, which are the first actions of the words in $\plan$. In Line \ref{line:choose_a}, one of those actions available in $s$ is executed and a successor state is chosen non-deterministically in Line \ref{line:choose_s}. Note that the agent cannot observe this successor state; we made it explicit only to formalize the execution.
In Line \ref{line:plan}, the agent assures to further follow the plan, keeping only the suffixes of those words in the plan that have as prefix the previously executed action sequence. The algorithm terminates when a full word in the plan is executed, causing $\epsilon$ to be included in $\plan$, and $\epsilon$ is chosen for execution.

\begin{algorithm}[t]
  \DontPrintSemicolon
  \KwData{NFA $\nfa_0=(S,\sinit,\Sigma,\delta,F)$; plan $\plan_0$ for $\nfa_0$.}
  \KwResult{Run of $\nfa$ reaching a final state.}
  $s:=\sinit$ \tcp*[r]{\footnotesize run starts in the initial state}
  $\plan:=\plan_0$ \tcp*[r]{\footnotesize agent will follow the plan $\plan_0$}
  \Repeat{$a=\epsilon$\label{line:endwhile}}{\label{line:while}
    \tcp{\footnotesize agent computes actions allowed by $\plan$}
    $\Sigma' := \{\first(w)\suchthat w\in\plan\}$\tcp*[r]{\footnotesize might contain $\epsilon$}\label{line:sigmaprime}
    \tcp{\footnotesize an available action from $\Sigma'$ is executed}
    $a :\in \Sigma'\cap (\delta(s)\cup\{\epsilon\})$ \label{line:choose_a} \;
    \If{$a\not=\epsilon$}{
      $s:\in\delta(s,a)$ \label{line:choose_s} \tcp*[r]{\footnotesize non-determ. succ. state}
      $\plan:=\{w\in\Sigma^*\suchthat aw\in\plan\}$\label{line:plan} \tcp*[r]{\footnotesize follow plan}
    }
  }
  \caption{Using a plan to reach a final state in an NFA.}
  \label{alg:exec}
\vspace*{1ex}
\end{algorithm}

To prove that upon termination we always reach a final state, we observe that as long as we follow a plan, i.e., execute a prefix $w$ of a word in the plan, we can be sure that (i) if $w$ is in the plan then we arrived at a final state, and (ii) if $w$ is not in the plan then we can always extend it to an executable word in the plan.


\begin{example}
  For the NFA $\nfa$ in Fig. \ref{fig:nfa} a) and its maximal plan $\plan_0=(ab+aab)(ab)^*$, two (of the infinitely many) possible executions of Algorithm \ref{alg:exec} are:
  
  {\small\smallskip%
    \renewcommand{\arraystretch}{0.9}
   \begin{center} 
  \begin{tabular}{|c@{\;\;}c@{\;\;}c@{\;\;}c|c@{\;\;}c@{\;\;}c@{\;\;}c|}\hline
    iter $i$ & $a_i$ & $s_i$ & $\plan_i$ &
    iter $i$ & $a_i$ & $s_i$ & $\plan_i$ 
    \\\hline
    0 & & $s_0$ & $(ab+aab)(ab)^*$ &
    0 & & $s_0$ & $(ab+aab)(ab)^*$ 
    \\
    1 & $a$ & $s_2$ & $(b+ab)(ab)^*$ &
    1 & $a$ & $s_3$ & $(b+ab)(ab)^*$ 
    \\
    2 & $a$ & $s_3$ & $b(ab)^*$ &
    2 & $b$ & $s_2$ & $(ab)^*$
    \\
    3 & $b$ & $s_2$ & $(ab)^*$ &
    3 & $\epsilon$ & $s_3$ & $(ab)^*$
    \\
    4 & $\epsilon$ & $s_3$ & $(ab)^*$ &
     &  &  & \\\hline
  \end{tabular}
  \end{center}}
\end{example}

\newcommand{\lemmainv}{Assume an execution of Algorithm \ref{alg:exec} with input NFA $\nfa_0=(S,\sinit,\Sigma,\delta,F)$ and its plan $\plan_0$, and let $s_0=\sinit$ and $w_0=\epsilon$. For each iteration $k\geq 1$ of the loop in Lines \ref{line:while}-\ref{line:endwhile}, let $a_k$, $s_{k}$ and $\plan_{k}$ be the values of $a$, $s$ respectively $\plan$ upon completed iteration, and let $w_k$ denote $a_1\ldots a_k$. 
\\
\indent Then before each loop iteration $k\geq 1$, (i) $s_{k-1}\in\delta^*(\sinit,w_{k-1})$, (ii) $\plan_{k-1}=\{w\in\Sigma^*\suchthat w_{k-1}w\in\plan_0\}$, and (iii) $\{\first(w)\suchthat w\in\plan_{k-1}\}\cap (\delta(s_{k-1})\cup\{\epsilon\})$ is not empty.}
\begin{lemma}
\label{lemma:inv}
\lemmainv
\end{lemma}

We conclude this section by discussing some aspects of termination of Algorithm~\ref{alg:exec}. 
\newcommand{\lemmatermin}{If Algorithm \ref{alg:exec} terminates then the final value of $s$ is a final state of the input NFA.}
\begin{lemma}
\label{lemma:basic_term}
\lemmatermin
\end{lemma}


\newcommand{\lemmafiniteterm}{For any NFA with a finite plan as input, Algorithm \ref{alg:exec} always terminates.}
\begin{lemma}
  \label{lemma:finite_term}
\lemmafiniteterm
\end{lemma}

\noindent Termination for infinite plans is discussed in Section \ref{sec:loop}.

\section{Plan synthesis}
\label{sec:synthesis}

Above we showed how to use plans to guide NFA executions to final states, without observing the (potentially non-deterministically chosen) visited states. Next we show how to synthesize such plans.

\subsection{The satisfaction of condition \Pone}

A plan $\plan$ for an NFA $\nfa$ is per definition a subset of $\lang(\nfa)$, i.e., each word in $\plan$ \emph{can} be accepted in $\nfa$. In order to satisfy condition \Pone in Definition \ref{def:plan}, we need to remove those words whose execution, due to non-determinism, might also lead to non-final states.

\begin{definition}
  \label{def:p1_language}
Let $\nfa$ be an NFA. The \emph{\Pone-language of $\nfa$} is the maximal sublanguage $\lang_{\Pone}\subseteq\lang(\nfa)$ of $\nfa$ 
that satisfies the condition:
\begin{enumerate}
\item[\Pone] For all $w\in\lang_{\Pone}$ it holds true that $\delta^*(\sinit,w)\subseteq F$.
\end{enumerate}
\end{definition}

Note that the \Pone-language of an NFA $\nfa$ is unique. In order to compute it, we build the determinization $\dfa$ of $\nfa$, for which $\lang(\dfa)=\lang(\nfa)$ holds. Note that for each $w\in\Sigma^*$, the state $\hat{s}=\hat{\delta}^*(\hat{s}_{\mathit{init}},w)$ of $\dfa$ is the set of all $\nfa$-states that can be reached in $\nfa$ with the word $w$ (where $\hat{s}=\emptyset$ if $w$ is not executable in $\nfa$). We consider all final states in $\dfa$ that include at least one non-final $\nfa$-state, and we make them non-final.

\begin{definition}
  \label{def:p1_restriction}
Let $\nfa\,{=}\,(S{,}\sinit{,}\Sigma{,}\delta{,}F)$ be an NFA with determinization $\dfa\,{=}\,(\hat{S}{,}\hat{s}_{\mathit{init}}{,}\Sigma{,}\hat{\delta}{,}\hat{F})$. The \emph{\Pone-determinization of $\nfa$} is the DFA $\dfa_{\Pone}\,{=}\,(\hat{S}{,}\hat{s}_{\mathit{init}}{,}\Sigma{,}\hat{\delta}{,}\hat{F}')$ with $\hat{F}' \,{=}\, \{\hat{s}\,{\in}\, \hat{F}\suchthat \hat{s}\,{\subseteq}\, F\}$.
\end{definition}

Then the resulting \Pone-determinization of $\nfa$ accepts exactly those words $w\in\lang(\nfa)$ for which $\delta^*(\sinit,w)\subseteq F$.

By using Lemma~\ref{lemma:detA} and the fact that the languages of $\nfa$ and of its determinization $\dfa$ are the same, we can show the following result.

\newcommand{\lemmapone}{Let $\nfa$ be an NFA, and let $\dfa_{\Pone}$ be its \Pone-determinization. Then $\lang(\dfa_{\Pone})$ is the \Pone-language of $\nfa$.}
\begin{lemma}
  \label{lemma:p1}
  \lemmapone
\end{lemma}

%

\begin{example}
For the NFA $\nfa$ in Fig. \ref{fig:nfa} a) with its determinization $\dfa$ in Fig. \ref{fig:nfa} b), we show the \Pone-determinization $\dfa_{\Pone}$ of $\nfa$ in Fig. \ref{fig:nfa}~c). Note that $\dfa$ accepts $a$, but $\dfa_{\Pone}$ does not, because under the states $\delta(s_0,a)=\{s_2,s_3\}$ that can be reached with $a$, $s_2$ is final but $s_3$ is not.
\end{example}

\subsection{Adding condition \Ptwo}

By Lemma \ref{lemma:p1}, the language of any \Pone-determinization satisfies condition \Pone in Definition \ref{def:plan}. To achieve a plan, we need to further restrict the language of the \Pone-determinization to satisfy also condition \Ptwo.

\begin{definition}
  \label{def:p2_language}
Let $\nfa$ be an NFA with \Pone-language $\lang_{\Pone}$. The \emph{\Ptwo-language of $\nfa$} is the maximal sublanguage $\lang_{\Ptwo}\subseteq\lang_{\Pone}$ with the following property:
\begin{enumerate}
  \item[\Ptwo] For each $w\in\prefixes(\lang_{\Ptwo})$ and each $s\in \delta^*(\sinit,w)$ there is $w'\in\Sigma^*$ with $ww'\in\lang_{\Ptwo}$ and  $\delta^*(s,w')\not=\emptyset$.
\end{enumerate}
\end{definition}

\noindent Note that the \Ptwo-language $\lang_{\Ptwo}$ of an NFA $\nfa$ is unique.

\begin{example}
  The language $\lang(\dfa_{\Pone})=(ab+ aab+ cab)(ab)^*$ of the \Pone-deter\-mini\-zation in Fig. \ref{fig:nfa} c) violates condition \Ptwo (in $\nfa$):  for the prefix $c$ of $cab\in \lang(\dfa_{\Pone})$, from $s_1\in\delta(s_0,c)=\{s_1,s_2\}$ we cannot continue the execution following the plan.
\end{example}

Assume an NFA $\nfa$. Let $S_F$ denote the set of those states of $\nfa$ from which a final state is reachable, and $\overline{S}_F$ the others.
  Condition \Ptwo requires that in $\nfa$, each execution of a prefix from the \Ptwo-language $\lang_{\Ptwo}$ of $\nfa$ should be extensible to an execution that is labeled with a word from $\lang_{\Ptwo}$, and condition \Pone requires that it ends in a final state.
  Thus, a word whose execution in $\nfa$ might cross the border from $S_F$ to $\overline{S}_F$ must not be the prefix of any word in $\lang_{\Ptwo}$.
  %

  Our idea is to iteratively remove such words from $\lang_{\Pone}$ for which some prefixes might cross the border from $S_F$ to $\overline{S}_F$, i.e., whose execution would violate condition \Ptwo. Technically, this could be done through the removal of transitions in $\dfa_{\Pone}$. However, in $\dfa_{\Pone}$ it is not directly visible which transitions need to be removed: Executing a transition in a state $\hat{s}$ of $\dfa_{\Pone}$ corresponds to executing it in one of the $\nfa$-states $s\in\hat{s}$. Some of these executions might cross the border from $S_F$ to $\overline{S}_F$ and others not. To make this information accessible, we 
  build the composition $\nfa_{\Pone}=\nfa\times\dfa_{\Pone}$ of an NFA $\nfa$ and its \Pone-determinization $\dfa_{\Pone}$.

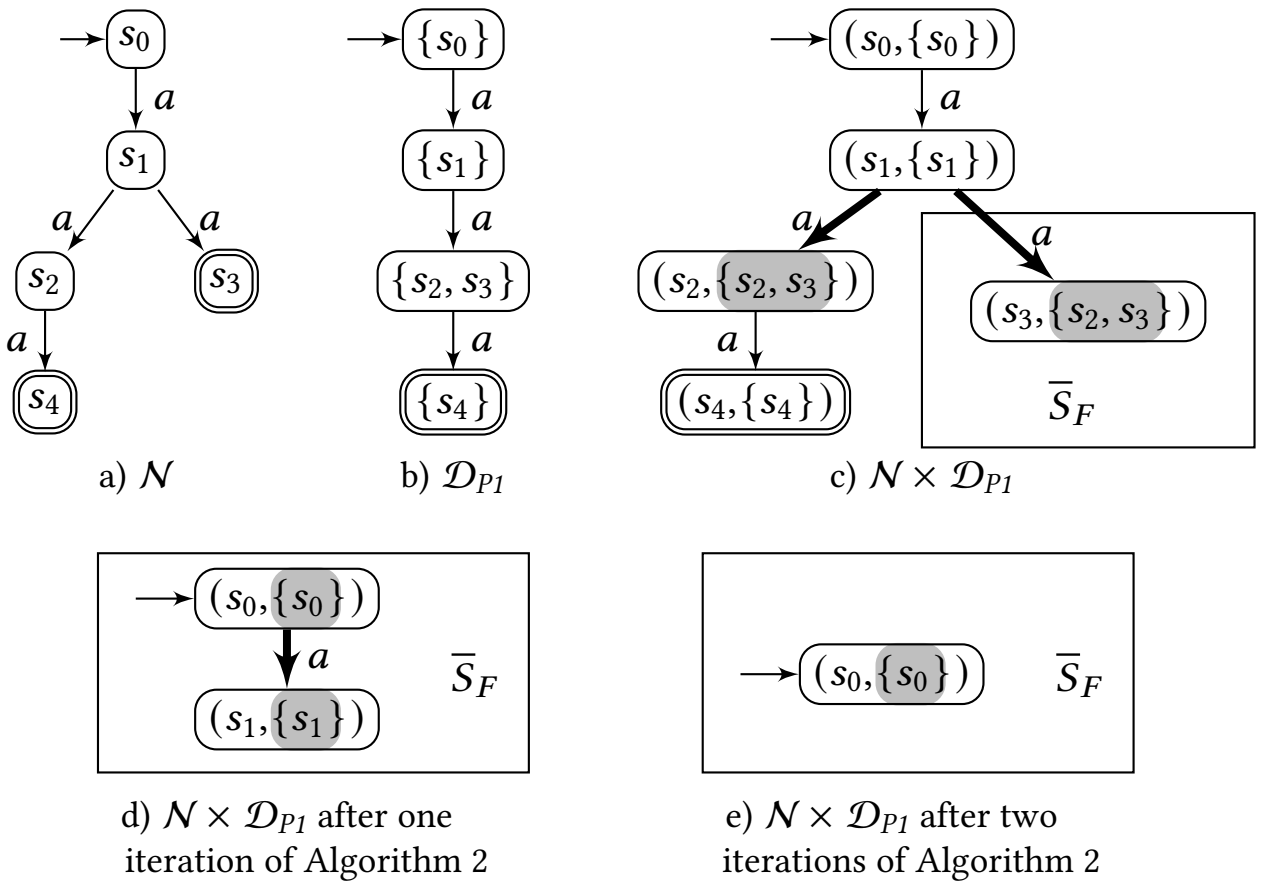
\begin{figure}[t]
  \centering
  \begin{tikzpicture}[font=\small]
      \begin{scope}
        \node at (0,-2.9) {\footnotesize a) $\nfa$};
        \node[nonfinal] (s0) at (0,0) {$s_0$};
        \node[nonfinal] (s1) at (0,-0.8) {$s_1$};
        \node[nonfinal] (s2) at (-0.6,-1.6) {$s_2$};
        \node[final] (s3) at (0.6,-1.6) {$s_3$};
        \node[final] (s4) at (-0.6,-2.4) {$s_4$};
        \draw[-latex'] (s0) -- node[right]{$a$} (s1);
        \draw[-latex'] (s1) -- node[left]{$a$} (s2);
        \draw[-latex'] (s1) -- node[right]{$a$} (s3);
        \draw[-latex'] (s2) -- node[left]{$a$} (s4);
        \draw[-latex'] (-0.5,0) -- (s0);
      \end{scope}

      \begin{scope}[xshift=2.1cm]
        \node at (0,-2.9) {\footnotesize b) $\dfa_{\Pone}$};
        \node[nonfinal] (s0) at (0,0) {$\{s_0\}$};
        \node[nonfinal] (s1) at (0,-0.8) {$\{s_1\}$};
        \node[nonfinal] (s23) at (0,-1.6) {$\{s_2,s_3\}$};
        \node[final] (s4) at (0,-2.4) {$\{s_4\}$};
        \draw[-latex'] (s0) -- node[right]{$a$} (s1);
        \draw[-latex'] (s1) -- node[right]{$a$} (s23);
        \draw[-latex'] (s23) -- node[right]{$a$} (s4);
        \draw[-latex'] (-0.7,0) -- (s0);
      \end{scope}

      \begin{scope}[xshift=5.2cm]
        \draw[color=black!25,fill=black!25,rectangle,rounded corners] (0.85,-1.6) rectangle (1.6,-2);
        \draw[color=black!25,fill=black!25,rectangle,rounded corners] (-1.35,-1.4) rectangle (-0.6,-1.8);
        \node at (0,-2.9) {\footnotesize c) $\nfa\times\dfa_{\Pone}$};
        \node[nonfinal] (s0) at (0,0) {$(s_0{,}\{s_0\})$};
        \node[nonfinal] (s1) at (0,-0.8) {$(s_1{,}\{s_1\})$};
        \node[nonfinal] (s2) at (-1.1,-1.6) {$(s_2{,}\{s_2,s_3\})$};
        \node[nonfinal] (s3) at (1.1,-1.8) {$(s_3{,}\{s_2,s_3\})$};
        \node[final] (s4) at (-1.1,-2.4) {$(s_4{,}\{s_4\})$};
        \draw[-latex'] (s0) -- node[right]{$a$} (s1);
        \draw[-latex',line width=1.5pt] (s1) -- node[left,xshift=-1pt]{$a$} (s2);
        \draw[-latex',line width=1.5pt] (s1) -- node[right,xshift=1pt]{$a$} (s3);
        \draw[-latex'] (s2) -- node[left]{$a$} (s4);
        \draw[-latex'] (-1,0) -- (s0);

        \draw (0,-1.15)--(2.2,-1.15)--(2.2,-2.7)--(0,-2.7)--cycle;
        \node at (1,-2.4) {$\overline{S}_F$};

      \end{scope}

      \begin{scope}[xshift=1cm,yshift=-3.7cm]
        \draw[color=black!25,fill=black!25,rectangle,rounded corners] (-0.1,0.2) rectangle (0.35,-0.2);
        \draw[color=black!25,fill=black!25,rectangle,rounded corners] (-0.1,-0.6) rectangle (0.35,-1); 
        \node at (0,-1.45) {\footnotesize d) $\nfa\times\dfa_{\Pone}$ after one};
        \node at (0,-1.75) {\footnotesize \phantom{d)} iteration of Algorithm \ref{alg:p2}};
        \node[nonfinal] (s0) at (0,0) {$(s_0{,}\{s_0\})$};
        \node[nonfinal] (s1) at (0,-0.8) {$(s_1{,}\{s_1\})$};
        \draw[-latex',line width=1.5pt] (s0) -- node[right]{$a$} (s1);
        \draw[-latex'] (-1,0) -- (s0);

        \draw (-1.25,0.3)--(1.6,0.3)--(1.6,-1.15)--(-1.25,-1.15)--cycle;
        \node at (1.25,-0.5) {$\overline{S}_F$};

      \end{scope}

      \begin{scope}[xshift=5cm,yshift=-3.7cm]
        \draw[color=black!25,fill=black!25,rectangle,rounded corners] (-0.1,-0.3) rectangle (0.35,-0.7);
        \node at (0,-1.45) {\footnotesize e) $\nfa\times\dfa_{\Pone}$ after two};
        \node at (0,-1.75) {\footnotesize \phantom{d)} iterations of Algorithm \ref{alg:p2}};
        \node[nonfinal] (s0) at (0,-0.5) {$(s_0{,}\{s_0\})$};
        \draw[-latex'] (-1,-0.5) -- (s0);
        \draw (-1.25,0.3)--(1.6,0.3)--(1.6,-1.15)--(-1.25,-1.15)--cycle;
        \node at (1.25,-0.5) {$\overline{S}_F$};
      \end{scope}

  \end{tikzpicture}
  \vspace*{-2ex}
  \caption{Example NFA and the computation of its \Ptwo-restriction (reachable fragments only; in b) all missing transitions lead to the non-final $\emptyset$ state).}
  \label{fig:ptwo}
  \vspace*{2ex}
\end{figure}

\begin{example}
  Consider $\nfa_{\Pone}=\nfa\times\dfa_{\Pone}$ in Fig. \ref{fig:nfa} d). Note that $\lang(\nfa_{\Pone})=\lang(\dfa_{\Pone})$, which is the \Pone-language of $\nfa$.
  
The states of $\nfa_{\Pone}$ are pairs $(s,\hat{s})$ of a state $s$ of $\nfa$ and a state $\hat{s}$ of the \Pone-determinization $\dfa_{\Pone}$ of $\nfa$ with $s\in\hat{s}$, such that each pair of states with the same second component are reachable with the same words. We want to limit the language of this composition to accept exactly the \Ptwo-language of $\nfa$. 

%
The composition state $(s_1,\{s_1,s_2\})\in\overline{S}_F$ is reachable but no final state can be reached from it, thus words leading to it must not be prefixes of words in a plan, as they would violate condition $\Ptwo$. To avoid the acceptance of any word with such a prefix, we remove all incoming $c$-labeled transitions not only to this state, but also to all other states with the same second component, because the same words lead to them. This might add new states to the $\overline{S}_F$ set, thus we iteratively repeat this process until no further transitions can be removed. In the given example one iteration suffices, removing both $c$-labeled transitions resulting in the NFA $\nfa_{\Ptwo}$ shown in Fig. \ref{fig:nfa} e), whose language $(ab+aab)(ab)^*$ is the \Ptwo-language of $\nfa$.
\end{example}

\begin{example}
  Fig. \ref{fig:ptwo} c) depicts an example composition $\nfa\times\dfa_{\Pone}$ that requires two iterations. The restricted composition's language became empty, indicating that there exists no plan for $\nfa$.
\end{example}

Lemma~\ref{lemma:loop-invariant} below states the basis of the necessary reduction to eventually achieve the \Ptwo-language of a given NFA. For generality, the lemma refers to an NFA with certain properties. The input NFA will, in general, not satisfy those properties. In our algorithm, we will instantiate the NFA in Lemma~\ref{lemma:loop-invariant} with the composition $\nfa\times\dfa_{\Pone}$ of the input NFA and its \Pone-determinization (see Lemma~\ref{lemma:nfa-p1:states-partition}), which is guaranteed to satisfy the required properties.

\newcommand{\lemmaloopinvariant}[3]{%
  Let $\nfa=(S,\sinit,\Sigma,\delta,F)$ be an NFA whose language satisfies condition \Pone, i.e., such that $\lang(\nfa)$ is the \Pone-language of $\nfa$.  Let $\lang_{\Ptwo}$ be the \Ptwo-language of $\nfa$. Furthermore, using $\lang_s=\{w\in\Sigma^*\suchthat s\in\delta^*(\sinit,w)\}$ for each $s\in S$, we assume for each pair of states $s,s'\in S$ that $\lang_s\cap\lang_{s'}\not=\emptyset$ implies $\lang_s=\lang_{s'}$.
  We define the following:
  \[
  \begin{array}{r@{\ }c@{\ }l}
    S_{\mathit{reach}} &=& \{s\in S\suchthat \exists w\in\Sigma^*.\, s\in\delta^*(\sinit,w)\}\\
    S_{F} &=& \{s\in S\suchthat \exists w\in\Sigma^*.\,\delta^*(s,w)\cap F\not=\emptyset\}\\
    \overline{S}_F &=& S\setminus S_F\\
    \closure(\overline{S}_F) &=&
    \{s\in S\suchthat \exists s'\in S_{\mathit{reach}} \cap \overline{S}_F.\,\lang_s=\lang_{s'}\}\\
    \delta'&=& \delta\setminus(S\times \Sigma\times \closure(\overline{S}_F))\\
    \nfa' &=& (S,\sinit,\Sigma,\delta',F)
  \end{array}
  \]
  Then,
  \begin{enumerate}[(i)]
  \item\label{#1}%
    $\lang(\nfa')$ is the \Pone-language of $\nfa'$;
  \item\label{#2}%
    for all $s,s'\in S$, $\lang'_s\cap\lang'_{s'}\neq\emptyset$ implies $\lang'_s=\lang'_{s'}$, where $\lang'_s$ is defined just like $\lang_s$ but with $\delta'$ instead of $\delta$; and
  \item\label{#3}%
    $\lang_{\Ptwo}$ is also the \Ptwo-language of $\nfa'$.
  \end{enumerate}
}
\begin{lemma}\label{lemma:loop-invariant}
  \lemmaloopinvariant{lemma:loop-invariant:i}{lemma:loop-invariant:ii}{lemma:loop-invariant:iii}
\end{lemma}

In the definition of $\closure(\overline{S}_F)$, $s'\in S_{\mathit{reach}} \cap \overline{S}_F$ is a reachable state from which no final state can be reached. Therefore, no $w\in\lang_{s'}$ is a viable prefix of a word in $\lang_{\Ptwo}$. Thus, any other state $s\in S$ reached with the same words as $s'$ (i.e., $\lang_{s}=\lang_{s'}$), can be removed from $\nfa$ (by letting $\delta'= \delta\setminus(S\times \Sigma\times \closure(\overline{S}_F))$) without affecting its \Ptwo-language.  This is stated in Lemma~\ref{lemma:loop-invariant} \textit{\ref{lemma:loop-invariant:iii}}.

Lemma~\ref{lemma:loop-invariant} is at the core of the loop of Algorithm~\ref{alg:p2} for computing the \Ptwo-language of an input NFA $\nfa$.
The algorithm starts by composing $\nfa$ with its \Pone-determinization $\dfa_{\Pone}$.  The resulting NFA $\nfa_{\Pone}=\nfa\times\dfa_{\Pone}$ accepts only the \Pone-language $\lang(\dfa_{\Pone})$ of $\nfa$, but it still contains all transitions of $\nfa$, which allows us to restrict the language of $\nfa_{\Pone}$ to also satisfy condition \Ptwo.
This restriction is implemented in the loop (Line~\ref{line:repeat}) that iteratively removes from its input NFA all transitions that lead to some state violating condition \Ptwo.  Such states are precisely identified in the set $\closure(\overline{S}_F)$ in Lemma~\ref{lemma:loop-invariant} and algorithmically captured by $\closurealg(\overline{S}_F)$ in Line~\ref{line:closure}. 


\begin{algorithm}[t]
  \DontPrintSemicolon
  \KwData{NFA $\nfa$ with \Pone-determinization $\dfa_{\Pone}$.}
  \KwResult{The \Ptwo-restriction of $\nfa$.}
  $\nfa_{\Pone}=\nfa\times\dfa_{\Pone}=(\prodelem{S},\sinitprod,\Sigma,\prodelem{\delta},\prodelem{F})$\label{line:nfaone}\;
  $\delta_0:=\prodelem{\delta}$\;\label{line:delta0}
  $i:=0$\;
  \Repeat{$\delta_i=\delta_{i-1}$}{\label{line:repeat}
    $S_{\mathit{reach}} := \{\prodelem{s}\in \prodelem{S}\suchthat \exists w\in\Sigma^*.\, \prodelem{s}\in\delta_i^*(\sinitprod,w)\}$\;\label{line:Sreach}
    $S_F := \{\prodelem{s}\in \prodelem{S}\suchthat \exists w\in\Sigma^*.\,\delta_{i}^{*}(\prodelem{s},w)\cap \prodelem{F}\not=\emptyset\}$\;\label{line:SF}
    $\overline{S}_F := \prodelem{S}\setminus S_F$\;\label{line:notSF}
    \tcp{\footnotesize recall: the state set of $\nfa_{\Pone}$ is $\prodelem{S}=S_\nfa\times S_{\dfa_{\Pone}}$ with $S_\nfa$ and $S_{\dfa_{\Pone}}$ being the state sets of $\nfa$ resp. $\dfa_{\Pone}$}
    $\closurealg(\overline{S}_F) := \{(s,\hat{s})\,{\in}\, \prodelem{S}\suchthat \exists s'\,{\in}\, S_{\nfa}.\, (s',\hat{s})\,{\in}\, S_{\mathit{reach}} \,{\cap}\, \overline{S}_F\}$\;\label{line:closure}
    $\delta_{i+1} := \delta_{i}\setminus(\prodelem{S}\times\Sigma\times\closurealg(\overline{S}_F))$\;\label{line:deltaiplus1}
    $i:=i+1$\;
  }\label{line:loop-end}
  \tcp{\footnotesize remove unreachable parts}
  $\delta_{\Ptwo} := \{(\prodelem{s},a,\prodelem{s}')\in\delta_i\suchthat \exists w\in\Sigma^*.\,\prodelem{s}\in\delta_i^*(\sinitprod,w)\}$\;
  \Return{$\nfa_{\Ptwo}=(\prodelem{S},\sinitprod,\Sigma,\delta_{\Ptwo},\prodelem{F})$}\label{line:return}\medskip
  \caption{Computing the \Ptwo-restriction of an input NFA.}
  \label{alg:p2}
  \vspace*{1ex}
\end{algorithm}

\begin{definition}
  \label{def:p2_restriction}
  The \emph{\Ptwo-restriction} of an NFA $\nfa$ is the NFA $\nfa_{\Ptwo}$ that is returned by Algorithm \ref{alg:p2} for the input $\nfa$.
\end{definition}

\begin{example}
We apply Algorithm \ref{alg:p2} to the NFA $\nfa_{\Pone}$ in Fig. \ref{fig:nfa} d). Since the state $(s_1,\{s_1,s_2\})$ is reachable but no word can be accepted from it, the algorithm removes its incoming transitions together with all other transitions to any state with identical second component, i.e., those to $(s_2,\{s_1,s_2\})$. The second iteration does not remove any further transitions and the algorithm terminates.
\end{example}

Algorithm~\ref{alg:p2} is mostly self explanatory after Lemma~\ref{lemma:loop-invariant}.  However, there are some crucial points to understand its correctness.  Firstly, we need to show that $\nfa_{\Pone}$ is under the conditions of Lemma~\ref{lemma:loop-invariant} so that we enter the loop with the expected invariant.  This is stated in Lemmas~\ref{lemma:nfa-p1:states-partition}, \ref{lemma:lang-nfa-p1:is-p1-lang} and~\ref{lemma:p2-lang-in-nfa-and-nfa-p1}.
Secondly, we have to show that the loop at Line~\ref{line:repeat} follows Lemma~\ref{lemma:loop-invariant}, for which showing $\closure(\overline{S}_F)=\closurealg(\overline{S}_F)$ in Lemma~\ref{lemma:alg-p2:loop-invariant} will be central.
To conclude correctness, we finally need to show that $\lang(\nfa_{\Ptwo})$ is the \Ptwo-language of $\nfa$ (Lemma~\ref{lemma:lang-nfa-p2:sat-p2-in:nfa-p2}) and that the algorithm terminates (Lemma~\ref{lemma:termination}).

\newcommand{\lemmanfaponestatespartition}[4]{%
  Assume an NFA $\nfa=(S,\sinit,\Sigma,\delta,F)$ with \Pone-de\-ter\-mini\-zation $\dfa_{\Pone}=(\hat{S},\hat{s}_{\mathit{init}},\Sigma,\hat{\delta},\hat{F}')$, and let $\nfa_{\Pone}=\allowbreak\nfa\times\dfa_{\Pone}=\allowbreak (S\times\hat{S},(s_{\mathit{init}},\hat{s}_{\mathit{init}}),\Sigma,\prodelem{\delta},F\times\hat{F}')$.  Then
  \begin{enumerate}[(i)]
  \item\label{#1}%
    for all $(s,\hat{s}),(s',\hat{s}')\in{S\times\hat{S}}$ with $s'\in\hat{s}'$ and $\hat{s}=\hat{s}'$, and for all $w\in\Sigma^*$, if $(s,\hat{s})\in\prodelem{\delta}^*((s_{\mathit{init}},\hat{s}_{\mathit{init}}),w)$ then also $(s',\hat{s}')\in\prodelem{\delta}^*((s_{\mathit{init}},\hat{s}_{\mathit{init}}),w)$;
  \item\label{#2}%
    for all $w\in\Sigma^*$ and $(s,\hat{s}),(s',\hat{s}')\in\prodelem{\delta}^*((s_{\mathit{init}},\hat{s}_{\mathit{init}}),w)$ it holds true that $\hat{s}=\hat{s}'$;
  \item\label{#3}%
    for all $(s,\hat{s}),(s',\hat{s}')\in{S\times\hat{S}}$, $\lang_{(s,\hat{s})}\cap\lang_{(s',\hat{s}')}\neq\emptyset$ implies $\lang_{(s,\hat{s})}=\lang_{(s',\hat{s}')}$  (with $\lang_{(s,\hat{s})}$ and $\lang_{(s',\hat{s}')}$ as in Lemma~\ref{lemma:loop-invariant});
  \item\label{#4}%
    for all $(s,\hat{s}),(s',\hat{s}')\in{S\times\hat{S}}$,
    \begin{itemize}
    \item[(\dag)]%
      if $\hat{s}=\hat{s}'$, then $\lang_{(s,\hat{s})}=\lang_{(s',\hat{s}')}$, and,
    \item[(\ddag)]%
      if $\lang_{(s,\hat{s})}=\lang_{(s',\hat{s}')}\neq\emptyset$, then $\hat{s}=\hat{s}'$.
    \end{itemize}
  \end{enumerate}%
}
\begin{lemma}\label{lemma:nfa-p1:states-partition}
  \lemmanfaponestatespartition{lemma:nfa-p1:states-partition:i}{lemma:nfa-p1:states-partition:ii}{lemma:nfa-p1:states-partition:iii}{lemma:nfa-p1:states-partition:iv}
\end{lemma}
Statements \ref{lemma:nfa-p1:states-partition:i} and \ref{lemma:nfa-p1:states-partition:ii} above rely on  Lemma~\ref{lemma:detA}, and they are used to prove \ref{lemma:nfa-p1:states-partition:iii} and \ref{lemma:nfa-p1:states-partition:iv}.
Notice that \ref{lemma:nfa-p1:states-partition:iii} ensures that $\lang_{(s,\hat{s})}\cap\lang_{(s',\hat{s}')}\neq\emptyset$ implies $\lang_{(s,\hat{s})}=\lang_{(s',\hat{s}')}$ while \ref{lemma:nfa-p1:states-partition:iv} connects the shape of the states and the words that lead to them stating that $\hat{s}=\hat{s}'$ iff $\lang_{(s,\hat{s})}=\lang_{(s',\hat{s}')}$ (provided $\lang_{(s,\hat{s})}$ or $\lang_{(s',\hat{s}')}$ are non-empty) which yields the definition of $\closurealg(\overline{S}_F)$.


\newcommand{\lemmanfaponeisponelang}{
  Consider the same conditions as in Lemma~\ref{lemma:nfa-p1:states-partition}. Then, the \Pone-language of $\nfa_{\Pone}$ is $\lang(\nfa_{\Pone})=\lang(\dfa_{\Pone})$.
}

\begin{lemma}\label{lemma:lang-nfa-p1:is-p1-lang}
\lemmanfaponeisponelang
\end{lemma}
%

\begin{figure}[t]
  \begin{center}
    \begin{tikzpicture}[font=\small]
      \begin{scope}[xshift=-0.2cm]
        \node at (0,-2.2) {\footnotesize a) $\nfa$};
        \node[nonfinal] (s0) at (0,0) {$s_0$};
        \node[nonfinal] (s1) at (-0.5,-0.8) {$s_1$};
        \node[final] (s2) at (0.5,-0.8) {$s_2$};
        \draw[-latex'] (s0) -- node[left]{$a$} (s1);
        \draw[-latex'] (s0) -- node[right]{$a$} (s2);
        \draw[-latex'] (s1) -- node[below]{$a$} (s2);
        \draw[-latex'] (s2) edge[loop,out=30,in=330,looseness=3] node[right]{$a$} (s2);
        \draw[-latex'] (-0.6,0) -- (s0);
      \end{scope}


      \begin{scope}[xshift=2cm]
        \node at (0,-2.2) {\footnotesize b) $\dfa_{\Pone}$};
        \node[nonfinal] (s0) at (0,0) {$\{s_0\}$};
        \node[nonfinal] (s12) at (0,-0.8) {$\{s_1,s_2\}$};
        \node[final] (s2) at (0,-1.6) {$\{s_2\}$};
        \draw[-latex'] (s0) -- node[left]{$a$} (s12);
        \draw[-latex'] (s12) -- node[left]{$a$} (s2);
        \draw[-latex'] (s2) edge[loop,out=20,in=340,looseness=3] node[right]{$a$} (s2);
        \draw[-latex'] (-0.8,0) -- (s0);
      \end{scope}

      \begin{scope}[xshift=5.5cm]
        \node at (0,-2.2) {\footnotesize c) $\nfa_{\Pone}=\nfa\times\dfa_{\Pone}=\nfa_{\Ptwo}$};
        \node[nonfinal] (s00) at (0,0) {$(s_0,\{s_0\})$};
        \node[nonfinal] (s112) at (-1.1,-0.8) {$(s_1,\{s_1,s_2\})$};
        \node[nonfinal] (s212) at (1.1,-0.8) {$(s_2,\{s_1,s_2\})$};
        \node[final] (s22) at (0,-1.6) {$(s_2,\{s_2\})$};
        \draw[-latex'] (s00) -- node[left,xshift=-2pt]{$a$} (s112);
        \draw[-latex'] (s00) -- node[right,xshift=2pt]{$a$} (s212);
        \draw[-latex'] (s112) -- node[left]{$a$} (s22);
        \draw[-latex'] (s212) -- node[right]{$a$} (s22);
        \draw[-latex'] (s22) edge[loop,out=11,in=349,looseness=3] node[right]{$a$} (s22);
        \draw[-latex'] (-1.2,0) -- (s00);
      \end{scope}

    \end{tikzpicture}
  \end{center}
  \vspace*{-3ex}
  \caption{$\dfa_{\Pone}$ induces loop unrollings on $\nfa_{\Pone}=\nfa\times\dfa_{\Pone}$ to ensure that its language is also its own \Pone-language.}
  \label{fig:nfa:loop}
  \vspace*{3ex}
\end{figure}
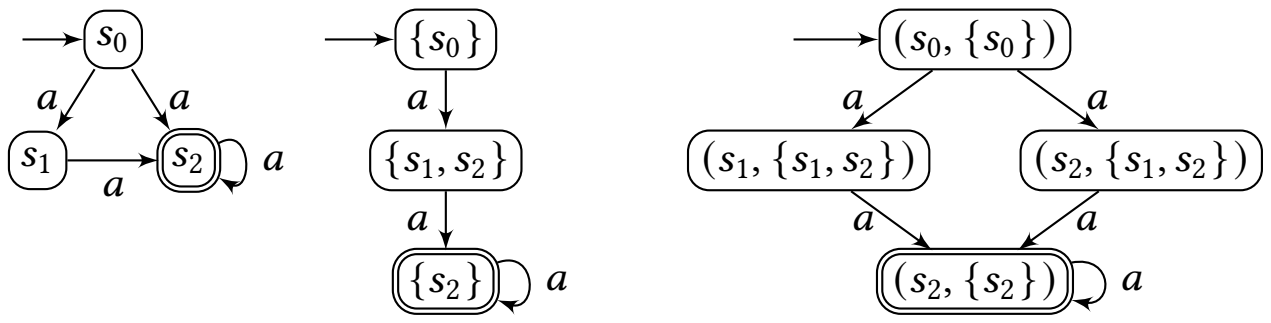

In particular, Fig.~\ref{fig:nfa:loop} highlights how $\dfa_{\Pone}$ induces loop unrollings on $\nfa_{\Pone}=\nfa\times\dfa_{\Pone}$ to ensure Lemma~\ref{lemma:lang-nfa-p1:is-p1-lang}.

\newcommand{\lemmaptwolanginnfaandnfapone}{%
  Under the conditions of Lemma~\ref{lemma:nfa-p1:states-partition}, if $\lang_{\Ptwo}$ is the \Ptwo-language of $\nfa$, then it is also the \Ptwo-language of $\nfa_{\Pone}$.
}
\begin{lemma}\label{lemma:p2-lang-in-nfa-and-nfa-p1}
  \lemmaptwolanginnfaandnfapone
\end{lemma}
The proof of Lemma~\ref{lemma:p2-lang-in-nfa-and-nfa-p1} focuses on Def.~\ref{def:p2_language} and uses Lemmas~\ref{lemma:p1} and~\ref{lemma:lang-nfa-p1:is-p1-lang} to show that $\lang_{\Ptwo}$ is a subset of the $\Pone$-language of $\nfa_{\Pone}$, and uses the definition of composition (Def.~\ref{def:comp}) to prove the rest of the conditions of  Def.~\ref{def:p2_language}.



The definition of the \Ptwo-language of an NFA $\nfa$ is only bound to the reachable part of $\nfa$ (see Def.~\ref{def:p2_language}).  Therefore, a language $\lang_\Ptwo$ is the \Ptwo-language of an NFA $\nfa$ only if it is also the \Ptwo-language of the NFA obtained by restricting $\nfa$ to its reachable transitions.  This is stated by the next proposition.

\begin{proposition}\label{prop:reach-preseves-p2}
  Let $\lang_{\Ptwo}$ be the \Ptwo-language of $\nfa{=}(s,\sinit,\Sigma,\delta,F)$.  Let $\delta' = \{(s,a,s')\in\delta\suchthat \exists w\in\Sigma^*.\,s\in\delta_i^*(\sinit,w)\}$ be the reachable transitions in $\nfa$.  Then $\lang_{\Ptwo}$ is also the \Ptwo-language of $\nfa'=(s,\sinit,\Sigma,\delta',F)$.
\end{proposition}

\newcommand{\lemmaalgptwoloopinvariant}{%
  Assume that an NFA $\nfa$ with \Ptwo-language $\lang_{\Ptwo}$ is input to Algorithm~\ref{alg:p2}.  If the algorithm terminates with the \Ptwo-restriction $\nfa_{\Ptwo}$, then $\lang_{\Ptwo}$ is also the \Ptwo-language of $\nfa_{\Ptwo}$.%
}
\begin{lemma}\label{lemma:alg-p2:loop-invariant}
  \lemmaalgptwoloopinvariant
\end{lemma}
%

  The fact that $\nfa_{\Pone}$ satisfies the conditions of Lemma~\ref{lemma:loop-invariant} follows from Lemmas~\ref{lemma:lang-nfa-p1:is-p1-lang}, \ref{lemma:nfa-p1:states-partition} \ref{lemma:nfa-p1:states-partition:iii}, and~\ref{lemma:p2-lang-in-nfa-and-nfa-p1}.
  Lemma~\ref{lemma:loop-invariant} is central to prove the invariance of the loop starting in Line~\ref{line:repeat}.  Note that $S_{\mathit{reach}}$, $S_F$, and $\overline{S}_F$ in Lines~\ref{line:Sreach}, \ref{line:SF}, and \ref{line:notSF} are defined just like in Lemma~\ref{lemma:loop-invariant}. 
  That $\closure(\overline{S}_F)=\closurealg(\overline{S}_F)$ can be proved with the help of Lemma~\ref{lemma:nfa-p1:states-partition} \ref{lemma:nfa-p1:states-partition:iv}.

\newcommand{\lemmalangnfaptwosatptwoinnfaptwo}{%
 Assume that Algorithm~\ref{alg:p2} terminates for an input NFA $\nfa$ and returns $\nfa_{\Ptwo}$.   Then $\lang(\nfa_{\Ptwo})$ is the \Ptwo-language of~$\nfa$.%
}
\begin{lemma}\label{lemma:lang-nfa-p2:sat-p2-in:nfa-p2}
  \lemmalangnfaptwosatptwoinnfaptwo
\end{lemma}
%
  By Lemma~\ref{lemma:alg-p2:loop-invariant} and Prop.~\ref{prop:reach-preseves-p2}, it suffices to show that $\lang(\nfa_{\Ptwo})$ satisfies condition \Ptwo.  This can be done by contradiction, showing that if it is not the case, then $\delta_i\neq\delta_{i-1}$. 

  \bigskip
  
Since $\delta_{i+1}=\delta_i\setminus(S\times\Sigma\times\closurealg(\overline{S}_F))$ and $\delta_0=\delta$ is a finite set, in the worst case, Alg.~\ref{alg:p2} ends with $\delta_{i+1}=\delta_i=\emptyset$, hence:
\begin{lemma}\label{lemma:termination}
  Algorithm~\ref{alg:p2} always terminates.
\end{lemma}

\noindent From Lemmas~\ref{lemma:lang-nfa-p2:sat-p2-in:nfa-p2} and \ref{lemma:termination} we conclude the following theorem.

\begin{theorem}
  \label{thm:main}
  Let $\nfa$ be an NFA with \Ptwo-restriction $\nfa_{\Ptwo}$. Then the following statements are true:
  \begin{enumerate}
  \item If $\lang(\nfa_{\Ptwo})$ is empty, then there exists no plan for $\nfa$.
  \item If $\lang(\nfa_{\Ptwo})$ is not empty, then it is a maximal plan for $\nfa$.
  \end{enumerate}
\end{theorem}




\section{Guaranteed termination under fairness}
\label{sec:loop}

Lemma \ref{lemma:finite_term} formulated that the execution of finite plans always terminates. However, not all plans are finite, and the execution of an infinite plan might but does not have to terminate, as it might get stuck in loops. For example, the maximal plan $(ab+aab)(ab)^*$ of the NFA in Fig. \ref{fig:nfa} allows the infinite execution $ababab\ldots$. In this case, termination could be enforced by always choosing $\epsilon$ in Line \ref{line:choose_a} of Alg. \ref{alg:exec} whenever available to terminate the execution.

\begin{figure}[t]
  \begin{center}
    \begin{tikzpicture}[font=\small]

      \begin{scope}
        \node at (0,-1.3) {\footnotesize $\nfa_{a}$};
        \node[nonfinal] (s0) at (0,0) {$s_0$};
        \node[final] (s1) at (0,-0.75) {$s_1$};
        \draw[-latex'] (s0) edge[loop right] node[above]{$a$} (s0);
        \draw[-latex'] (s0) edge node[left]{$a$} (s1);
        \draw[-latex'] (s1) edge[loop right] node[above]{$b$} (s1);
        \draw[-latex'] (0,0.5) -- (s0);
      \end{scope}
      
      \begin{scope}[xshift=2.6cm]
        \node at (0,-1.3) {\footnotesize $\nfa_{b}$};
        \node[nonfinal] (s0) at (0,0) {$s_0$};
        \node[nonfinal] (s1) at (1,0) {$s_1$};
        \node[final] (s2) at (0,-0.75) {$s_2$};
        \draw[-latex'] (s0) edge[bend left=30] node[above]{$a$} (s1);
        \draw[-latex'] (s1) edge[bend left=30] node[below]{$b$} (s0);
        \draw[-latex'] (s0) edge node[left]{$b$} (s2);
        \draw[-latex'] (0,0.5) -- (s0);
      \end{scope}

      \begin{scope}[xshift=5.2cm]
        \node at (0,-1.3) {\footnotesize $\nfa_{c}$};
        \node[nonfinal] (s0) at (0,0) {$s_0$};
        \node[final] (s1) at (0,-0.75) {$s_1$};
        \draw[-latex'] (s0) edge[loop right] node[above]{$a$} (s0);
        \draw[-latex'] (s0) edge[loop left] node[above]{$b$} (s0);
        \draw[-latex'] (s0) edge node[left]{$b$} (s1);
        \draw[-latex'] (s1) edge[loop right] node[above]{$c$} (s1);
        \draw[-latex'] (0,0.5) -- (s0);
      \end{scope}
    \end{tikzpicture}
  \end{center}
  \vspace*{-3ex}
  \caption{Illustrations for Example \ref{ex:term}.}
  \label{fig:nfa_infinite}
  \vspace*{1ex}
\end{figure}
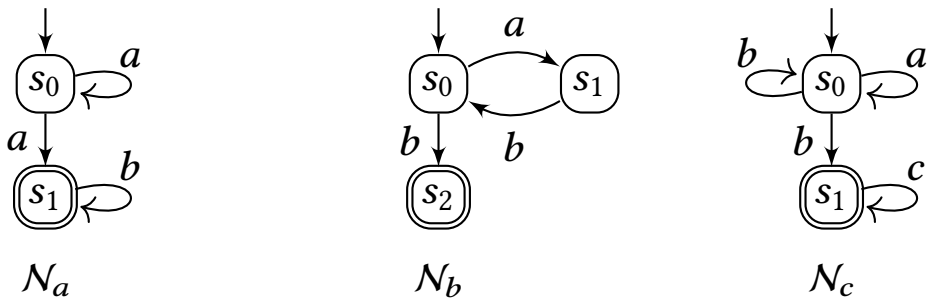

This, however, is not sufficient to assure termination, e.g., for the maximal plan $(ab)^*b$ of the NFA $\nfa_b$ in Fig. \ref{fig:nfa_infinite}. Instead, what would work to enforce termination here is to limit the infinite maximal plan $(ab)^*b$ to the finite plan $b$.

Unfortunately, also such a reduction is not always possible. For example, the NFA $\nfa_a$ in Fig. \ref{fig:nfa_infinite} does not have any finite plan. In such cases, we suggest to pose reasonable fairness assumptions that assure termination even for infinite plans. 

\begin{example}
  \label{ex:term}
  In Fig. \ref{fig:nfa_infinite}, the NFA $\nfa_{a}$ has an infinite plan described by the regular expression $a^*abb^*$, but it has no finite plan. To assure termination for the infinite plan, Algorithm~\ref{alg:exec} needs to implement fairness in Line~\ref{line:choose_s} regarding the successor of the action $a$ executed in state $s_0$, repeatedly considering both $s_0$ and $s_1$.
  
  In the NFA $\nfa_{b}$, Algorithm~\ref{alg:exec} needs to exercise fairness in Line~\ref{line:choose_a} by considering both actions $a$ and $b$ when choosing an available action in state $s_0$.
  Notice that it is not sufficient to repeatedly choose $b$ in general, but it needs to be considered especially in $s_0$.

  The NFA $\nfa_{c}$ is another example without any finite plan. In this case, fairness needs to be exercised in both Lines~\ref{line:choose_a} and~\ref{line:choose_s}: actions $a$ and $b$ must be repeatedly considered at $s_0$ and, if $b$ is chosen, then both states $s_0$ and $s_1$ must be considered repeatedly.
\end{example}

We formalize these concepts, starting with fairness assumptions for NFAs, and generalizing it later to executions of Algorithm \ref{alg:exec}.

\begin{definition}
  \label{def:fairA}
  Assume an NFA $\nfa=(S,\sinit,\Sigma,\delta,F)$, a plan $\plan$ for $\nfa$, and an infinite execution $\pi=s_0 a_1 s_1\ldots$ of $\nfa$ with $s_0=\sinit$. We say that $\pi$ \emph{follows} $\plan$ iff $a_1\ldots a_i\in\prefixes(\plan)$ for each $i\in\N$. Using
  $I_s=\{i\in\N\suchthat s_i=s\}$ for each $s\in S$ and
  $I_{s,a}=\{i\in I_s\suchthat a_1\ldots a_i a\in\prefixes(\plan)\}$ for each $a\in\delta(s)$, we define $\pi$ to be \emph{$\plan$-fair} iff
  \begin{itemize}
  \item[\Fzero] $\pi$ follows $\plan$,
  \item[\Fone] $I_s$ is finite for each final state $s\in F$,
  \end{itemize}
  and for each $s\in S$, $a\in\delta(s)$, and $s'\in \delta(s,a)$, if $I_{s,a}$ is infinite then
  \begin{itemize}
  \item[\Ftwo] $a_{i+1}=a$ for infinitely many $i\in I_{s,a}$, and
  \item[\Fthree] $s_{i+1}=s'$ for infinitely many $i\in I_{s,a}$.
  \end{itemize}
  We call an execution in $\nfa$ \emph{$\plan$-unfair} iff it is not $\plan$-fair.
\end{definition}

Lemma \ref{lemma:fairA} states that there exist no infinite $\plan$-fair executions. The intuition behind it is as follows. Assume an infinite execution $\pi$ of an NFA $\nfa$ that follows a plan $\plan$. Then $\pi=\pi_n'\pi_n$ has a prefix $\pi_n'$ of some length $n$ after which each visited state is visited infinitely often, and each action used in a state is used there infinitely often. Using this information, we can construct an NFA~$\nfa_n$ that starts in the $n$th state of $\pi$ and restricts $\nfa$ to those transitions that occur on some $\plan$-consistent extension of the $n$-prefix of $\pi$.
Then the suffix $\pi_n$ remains in an SCC\footnote{A strongly connected component (SCC) in an NFA is a maximal subset of states that are mutually reachable from each other. An SCC is \emph{bottom} if no state in the SCC can reach a state outside the SCC.} in $\nfa_n$. The fairness conditions \Ftwo and \Fthree together guarantee, that this SCC is bottom and each of its states is visited infinitely often. In addition, following the plan maintains the reachability of at least one final state, thus there must be a final state in that bottom SCC, whose infinite visit violates condition $\Fone$. Thus all infinite executions of the NFA are $\plan$-unfair.

\newcommand{\lemmafairA}{Let $\nfa$ be an NFA and $\plan$ a plan for $\nfa$. Then each infinite execution of $\nfa$ is $\plan$-unfair.}
\begin{lemma}
  \label{lemma:fairA}
\lemmafairA
\end{lemma}
Now we turn our attention to Algorithm \ref{alg:exec}.
Assume it is called with an NFA $\nfa=(S,\sinit,\Sigma,\delta,F)$ and a plan $\plan$ for $\nfa$.
Furthermore, let $\dfa_{\Pone}=(S_{\Pone},s_{\mathit{init},{\Pone}},\Sigma,\delta_{\Pone},F_{\Pone})$ be the \Pone-determinization of $\nfa$, and let $\nfa_{\Ptwo}=(S_{\Ptwo},s_{\mathit{init},{\Ptwo}},\Sigma,\delta_{\Ptwo},F_{\Ptwo})$ be the \Ptwo-restriction of $\nfa$.
\begin{definition}
Assume $\pi=s_0a_1s_1a_2\ldots$ with $s_i\in S$ and $a_j\in \Sigma$ for all $i\in\N$ and $j\in\Npos$. An execution of Algorithm~\ref{alg:exec} \emph{follows} $\pi$ iff for each loop iteration $i\in\Npos$, $s_{i-1}=s$ is the current state before the iteration, and $a_i=a$ is the chosen action in Line \ref{line:choose_a}. 
\end{definition}
\begin{definition}
  \label{lemma:fairB}
  Assume an execution of Algorithm \ref{alg:exec} that follows $s_0a_1s_1a_2\ldots$.
  An execution $s_0'a_1's_1'a_2'\ldots$ in $\nfa_{\Ptwo}$ \emph{matches} $\pi$  iff $s_0'=(s_0,\{s_0\})$ and for each $i\in\Npos$ it holds true that $a_i'=a_i$ and $s_i'=(s_i,\hat{s}_i)$ for some $\hat{s}_i\subseteq S$.
\end{definition}

\newcommand{\lemmaunique}{  Assume an execution of Algorithm \ref{alg:exec} that follows $\pi=s_0a_1s_1a_2\ldots$. Then there is a unique execution in $\nfa_{\Ptwo}$ that matches $\pi$.}
\begin{lemma}
  \label{lemma:unique}
  \lemmaunique
\end{lemma}

We define fairness for the execution in Algorithm \ref{alg:exec} with input NFA $\nfa$ and plan $\plan$ via $\plan$-fairness of the matching execution in~$\nfa_{\Ptwo}$.

\begin{definition}
\label{def:fairB}
An infinite execution of Algorithm \ref{alg:exec} with input NFA $\nfa$ and plan $\plan$ following $\pi=s_0a_1s_1a_2\ldots$ is \emph{fair} iff the unique execution in $\nfa_{\Ptwo}$ that matches $\pi$ is $\plan$-fair.
\end{definition}

In other words, an infinite execution of Algorithm~\ref{alg:exec} is fair iff (i)~$\epsilon$ is not offered infinitely often as possible action in $\Sigma'$, and in each state that is visited infinitely often, (ii) each infinitely often offered enabled action is taken infinitely often, and (iii) each potential successor of such actions is chosen infinitely often as the successor state. Under this fairness assumption we can guarantee termination.

\newcommand{\lemmaunfair}{ If Algorithm \ref{alg:exec} is called with an input NFA $\nfa$ and a plan $\plan$ for $\nfa$,  then each infinite execution of Algorithm \ref{alg:exec} is $\plan$-unfair.}
\begin{lemma}
\label{lemma:unfair}
\lemmaunfair
\end{lemma}


\section{Experimental results}
\label{sec:experimental}

\newcommand{\rbot}{$\rho$-\textsc{bot}\xspace}

We have implemented our algorithm in a prototype tool developed in Python.
To evaluate the scalability of our algorithm, we run the tool on two different examples. The first corresponds to Arm2D2 (Example~\ref{ex:Arm2D2}), and the second is a robot, called \rbot, moving on a board with obstacles. All experiments were conducted on a computer with an AMD Ryzen 7 processor and 40GB of RAM.

\begin{figure}[t]
    \centering
    \resizebox{\columnwidth}{!}{
        \input{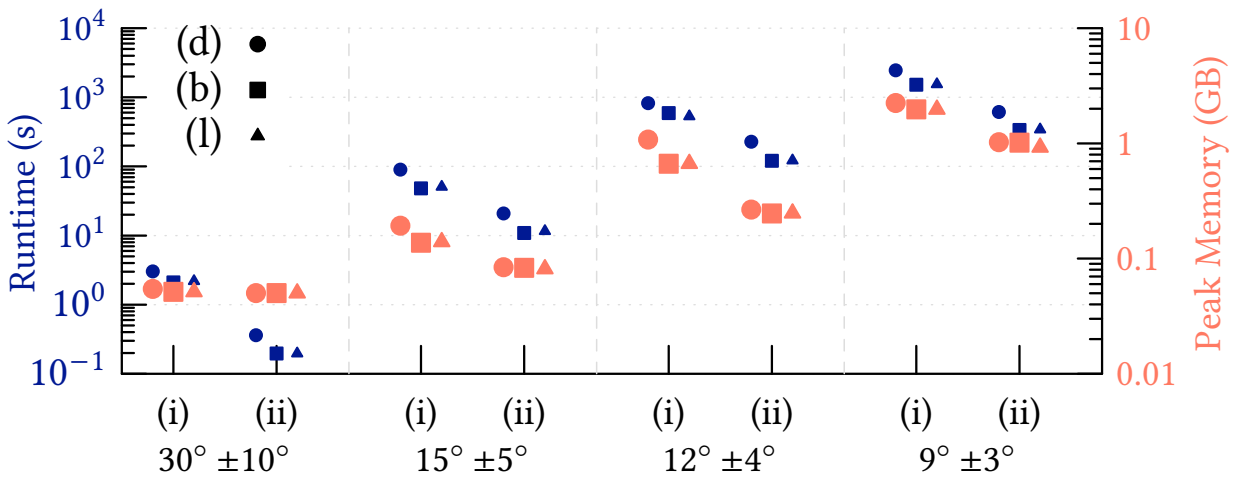}
    }
    \caption{Runtime and peak memory for Arm2D2.}
    \label{fig:arm2d2-runtime-memory}
    \vspace*{1ex}
\end{figure}

Experiments on Arm2D2 are reported in Fig.~\ref{fig:arm2d2-runtime-memory}.  We have considered the three model types introduced in Section \ref{sec:intro} as motivating example, differing in the behavior at rotation limits: type (l) has looping control actions, type (b) silently blocks control actions, and type (d) adds a new action to indicate the limit.  In the figure, these model types are indicated using different dot shapes.  Moreover, we considered four different dimensions of the model depending on the degrees of rotation expected by control actions and the rotation drift error in each case.  They are indicated with $r^\circ{\pm}d^\circ$ on the $x$-axis, where $r$ is the intended rotation and $d$ the drift.  Finally, we define two different planning settings: in (i) the arm is initially in a straight standing position and the goal is set in an area directly below, near the base joint; in (ii), the arm is lying straight at one extreme and the goal area is in the opposite extreme, around $30^\circ$  before reaching the $180^\circ$ rotation at the base joint. The two types of setting are also indicated on the $x$-axis.
The blue colored dots indicate the runtime ($y$-axis on the left) and the red ones indicate the peak memory usage ($y$-axis on the right), both set in a logarithmic scale.
The type (d) model with rotation $9^\circ{\pm}3^\circ$ under goal (ii) has the lowest performance, taking about 41 minutes and using slightly above 2GB of memory. Notice that the model for rotation $12^\circ{\pm}4^\circ$, which is almost half the size, takes one order of magnitude less on both runtime and memory usage.
We remark that in all cases the tool is able to derive plans.

\begin{figure}[tbp]
  \centering
  \begin{tikzpicture}[font=\small, scale=0.69] 
    \draw [thick] (0,0) rectangle +(1,1);
    \draw [thick, fill=black!30] (0,1) rectangle +(1,1);
    \draw [thick] (0,2) rectangle +(1,1);
    \draw [thick] (0,3) rectangle +(1,1);
    \draw [thick] (0,4) rectangle +(1,1);
    \draw [thick] (1,0) rectangle +(1,1);
    \draw [thick] (1,1) rectangle +(1,1);
    \draw [thick, fill=black!30] (1,2) rectangle +(1,1);
    \draw [thick] (1,3) rectangle +(1,1);
    \draw [thick] (1,4) rectangle +(1,1);
    \draw [thick] (2,0) rectangle +(1,1);
    \draw [thick, fill=black!30] (2,1) rectangle +(1,1);
    \draw [thick, fill=black!30] (2,2) rectangle +(1,1);
    \draw [thick, fill=black!30] (2,3) rectangle +(1,1);
    \draw [thick] (2,4) rectangle +(1,1);
    \draw [thick] (3,0) rectangle +(1,1);
    \draw [thick] (3,1) rectangle +(1,1);
    \draw [thick] (3,2) rectangle +(1,1);
    \draw [thick] (3,3) rectangle +(1,1);
    \draw [thick] (3,4) rectangle +(1,1);
    \draw [thick] (4,0) rectangle +(1,1);
    \draw [thick] (4,1) rectangle +(1,1);
    \draw [thick] (4,2) rectangle +(1,1);
    \draw [thick] (4,3) rectangle +(1,1);
    \draw [thick] (4,4) rectangle +(1,1);

    \node at (0.5,0.5) {Start};
    \node at (4.5,4.5) {Goal};

    \draw [fill=black!60] (1.25,0.5) -- (1.12,0.75) -- (1.25,0.45) -- cycle;
    \draw [fill=black!60] (1.75,0.5) -- (1.88,0.75) -- (1.75,0.45) -- cycle;
    \draw [fill=black!40] (1.2,0.54) rectangle (1.3,0.62);
    \draw [fill=black!40] (1.8,0.54) rectangle (1.7,0.62);
    \draw [fill=black!20]
      (1.15,0.25) [rounded corners=1.5pt] --
      (1.25,0.75) [rounded corners=1.5pt] --
      (1.75,0.75) [rounded corners=2.0pt] --
      (1.85,0.25) [rounded corners=2.0pt] --
      cycle;
    \draw [fill=white]
      (1.3,0.5) [rounded corners=1.0pt] --
      (1.3,0.67) [rounded corners=1.0pt] --
      (1.45,0.67) [rounded corners=0pt] --
      (1.45,0.5) [rounded corners=0pt] --
      cycle;
    \draw [fill=white]
      (1.7,0.5) [rounded corners=1.0pt] --
      (1.7,0.67) [rounded corners=1.0pt] --
      (1.55,0.67) [rounded corners=0pt] --
      (1.55,0.5) [rounded corners=0pt] --
      cycle;
    \draw [fill=white]
      (1.35,0.42) [rounded corners=1.0pt] --
      (1.35,0.3) [rounded corners=1.0pt] --
      (1.65,0.3) [rounded corners=0pt] --
      (1.65,0.42) [rounded corners=0pt] --
      cycle;

    \draw [-{Latex[length=4pt]},very thick] (1.5,1.1) -- (1.5,1.65);
    \draw [-{Latex[length=4pt]},very thick] (2.1,0.5) -- (2.65,0.5);
    \node[anchor=east] at (1.55,1.65) {$B$};
    \node[anchor=west] at (2.45,0.75) {$B$};

    \node[anchor=south west] at (5.2,-0.4)
      {\begin{minipage}{4.65cm}
          If \rbot is in cell $(1,0)$, action $B$ moves it to either $(1,1)$ or $(2,0)$.  If action $S$ is not available, then \rbot may get stuck at $(1,1)$ without any further possible action.  The second model has only infinite plans and they must contain the set $BB(SB)^*BBBBBBBB$.  Fairness in the alternation of $S$ and $B$ eventually takes \rbot to cell $(2,0)$ where the remaining sequence of $B$ actions will lead it to the goal cell.\vspace{-1.5ex}
       \end{minipage}};
  \end{tikzpicture}
  \caption{\rbot on a $5{\times}5$ grid with $5$ obstacles.}%
  \label{fig:grid}
\end{figure}

\begin{figure}[t]
  \centering
  \resizebox{\columnwidth}{!}{
    \input{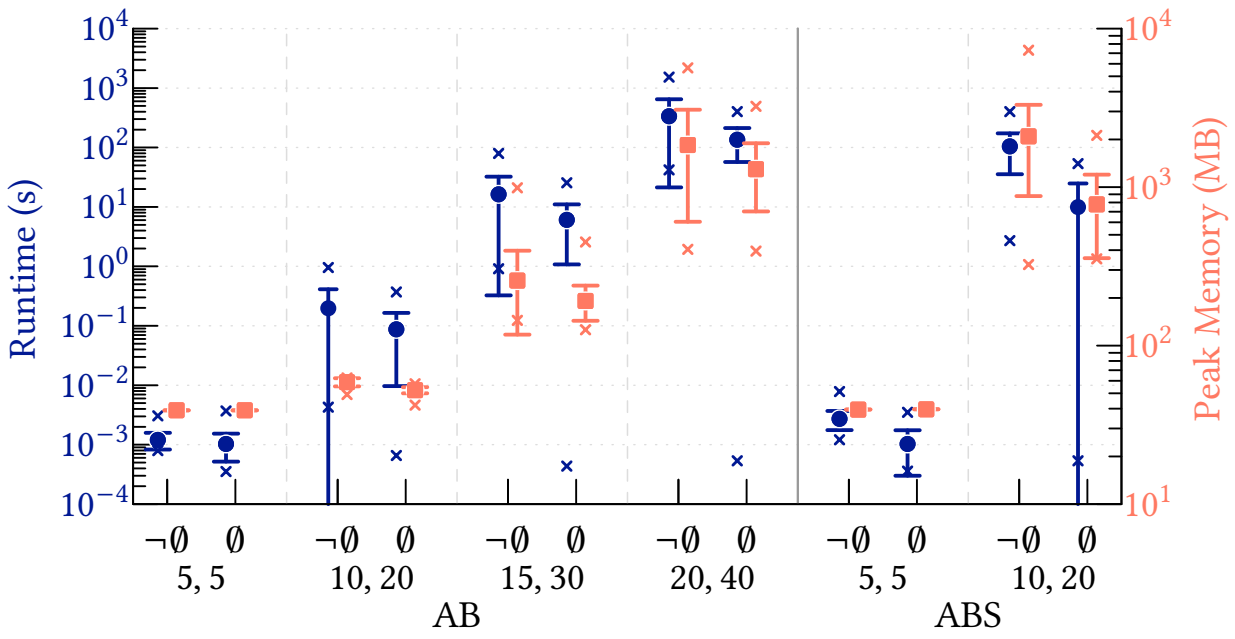}
  }
  \caption{Runtime and peak memory consumption for \rbot.}
  \label{fig:grid-runtime-memory}
\end{figure}

For the second set of experiments, we let \rbot move in an $n\times n$ grid environment. The grid contains a start cell (initial state) at the bottom-left position $(0,0)$ and a goal cell (the only final state) at the top-right position $(n{-}1,n{-}1)$ and is completed with $m$ fixed obstacles that are not placed at start or goal cells.  The objective of \rbot is to reach the goal cell from the start cell without visiting cells with obstacles (see Fig.~\ref{fig:grid}).
The problem is that \rbot is located in a physically inaccessible place and has broken parts of the control actions.  The best the technicians could do is to recover two control actions: $A$, which moves \rbot either north or west, and $B$, which moves it either north or east.  When both successors of an action are feasible, the transition is non-deterministic; if exactly one successor is feasible, then the action becomes deterministic; if neither is feasible, then the action is not available at that cell.
We also consider a second model of \rbot with a third control action $S$ that moves \rbot south when available. We call the first type of model $\mathrm{AB}$, and the second one  $\mathrm{ABS}$.

The experimental outcome is reported in Fig~\ref{fig:grid-runtime-memory}.  In order to understand scalability, we tried both models in different dimensions of the grid and number of obstacles (noted with $n, m$ in the $x$-axis of the figure, for $n \times n$ grids with $m$ obstacles).  In each of the instances, we tried numerous random placements of the obstacles and in each case randomly selected 50 settings with solution and 50 in which no plan exists (i.e. $\lang(\nfa_{\Ptwo})=\emptyset$), indicated respectively with $\neg\emptyset$ and $\emptyset$ on the $x$-axis. The figure indicates average, standard deviation, and maximum and minimum values for runtime (blue) and peak memory usage (red). We do not report larger $\mathrm{ABS}$-models as they run out of memory.

We remark that, while $\mathrm{AB}$-models tend to have more scenarios without plans, scenarios for $\mathrm{ABS}$ models are highly likely to have a solution.  However, solutions may unavoidably need to assume fairness.

\section{Conclusion}
\label{sec:conc}

In this paper, we proposed a novel notion of plans for finite-state systems with non-deterministic actions and unobservable states, and presented an approach for the computation of such plans. The proposed solution results in output plans that grow exponentially with respect to the input NFA. Our next steps will focus on mitigating this growth, and in particular, in the extraction of finite plans.  We will also consider the reinterpretation of the notions in a probabilistic setting.
\IGNORE{Furthermore, it would be interesting to investigate our notion of plan under different notions of observability, and to consider plans for coalitions of groups of agents.}

\FloatBarrier
\afterpage{\balance}
\bibliographystyle{acm}
\bibliography{references.bib}

\clearpage
\nobalance


\appendix

\setlength{\textfloatsep}{8pt plus 2pt minus 2pt}

\section{Proofs}
\label{sec:proofs}

\begin{figure}[htbp]
  \centering
  \begin{tikzpicture}[font=\small, xscale=0.8, yscale=0.7] 
    \begin{scope}
      \node (th1)  at (0,0)      {Theorem~\ref{thm:main}};
      \node (th1c) at (0,-0.4)   {(Total correc. Alg.~\ref{alg:p2})};
      \node (l12)  at (1.5,0.8)  {Lm.~\ref{lemma:termination}}; 
      \node[anchor=west] (l12c) at (1.1,0.4)    {(Termination Alg.~\ref{alg:p2})};
      \node (l11)  at (-1.5,0.8) {Lm.~\ref{lemma:lang-nfa-p2:sat-p2-in:nfa-p2}};
      \node[anchor=east] (l11c) at (-1.1,0.4)  {(Part. correc. Alg.~\ref{alg:p2})};
      \node (l10)  at (0,1.6)    {Lm.~\ref{lemma:alg-p2:loop-invariant}};
      \node (p1)   at (-3,2.6)   {Prop.~\ref{prop:reach-preseves-p2}};
      \node (l6)   at (-1.5,2.6) {Lm.~\ref{lemma:loop-invariant}};
      \node (l7)   at (0,2.6)    {Lm.~\ref{lemma:nfa-p1:states-partition}};
      \node (l9)   at (1.5,2.6)  {Lm.~\ref{lemma:p2-lang-in-nfa-and-nfa-p1}};
      \node (l8)   at (3,3.4)    {Lm.~\ref{lemma:lang-nfa-p1:is-p1-lang}};
      \node (l5)   at (1.5,3.4)  {Lm.~\ref{lemma:p1}};
      \node (l1)   at (0,4.2)    {Lm.~\ref{lemma:detA}};

      \path[-latex']
      (l1)  edge (l5)
      (l1)  edge (l7)
      (l5)  edge (l9)
      (l6)  edge (l10)
      (l7)  edge (l10)
      (l8)  edge (l9)
      (l8)  edge[bend left=30] (l10)
      (l9)  edge (l10)
      (p1)  edge[bend right=10] (l10)
      (p1)  edge[bend right=10] (l11)
      (l10) edge (l11)
      (l11) edge (th1)
      (l12) edge (th1);
    \end{scope}

    \begin{scope}[yshift=-3.8cm]
      \node (tcfp1) at (-2.4,0)    {Total correc. Alg.~\ref{alg:exec}};
      \node (tcfp2) at (-2.4,-0.4) {for finite plans};
      \node (l3)    at (0,1.6)     {Lm.~\ref{lemma:basic_term}};
      \node (l3c)   at (0,1.2)     {(Part. correc. Alg.~\ref{alg:exec})};
      \node (l4)    at (-3.4,1.8)  {Lm.~\ref{lemma:finite_term}};
      \node (l4x)   at (-3.4,1.4)  {(Termination Alg.~\ref{alg:exec}};
      \node (l4c)   at (-3.4,1)    {on finite plans)};
      \node (l2)    at (0,2.6)     {Lm.~\ref{lemma:inv}};
      \node (cfip1) at (2.4,0)     {Correctness Alg.~\ref{alg:exec}};
      \node (cfip2) at (2.4,-0.4)  {under fairness};
      \node (l15)   at (3.4,1.8)   {Lm.~\ref{lemma:unfair}};
      \node (l15x)  at (3.4,1.4)   {(Termination Alg.~\ref{alg:exec}};
      \node (l15c)  at (3.4,1)     {under fairness)};
      \node (l14)   at (4,2.6)     {Lm.~\ref{lemma:fairA}};
      \node (l13)   at (2.8,2.6)   {Lm.~\ref{lemma:unique}};

      \path[-latex']
      (l2)  edge (l3)
      (l3c)  edge (tcfp1)
      (l3c)  edge (cfip1)
      (l4c)  edge (tcfp1)
      (l13) edge (l15)
      (l14) edge (l15)
      (l15c) edge (cfip1);

    \end{scope}

  \end{tikzpicture}
  \caption{Lemma dependencies of the results in this paper. An arrow $A \to B$ indicates that the proof of statement $B$ requires statement $A$.}
  \label{fig:lm-dep}
\end{figure}
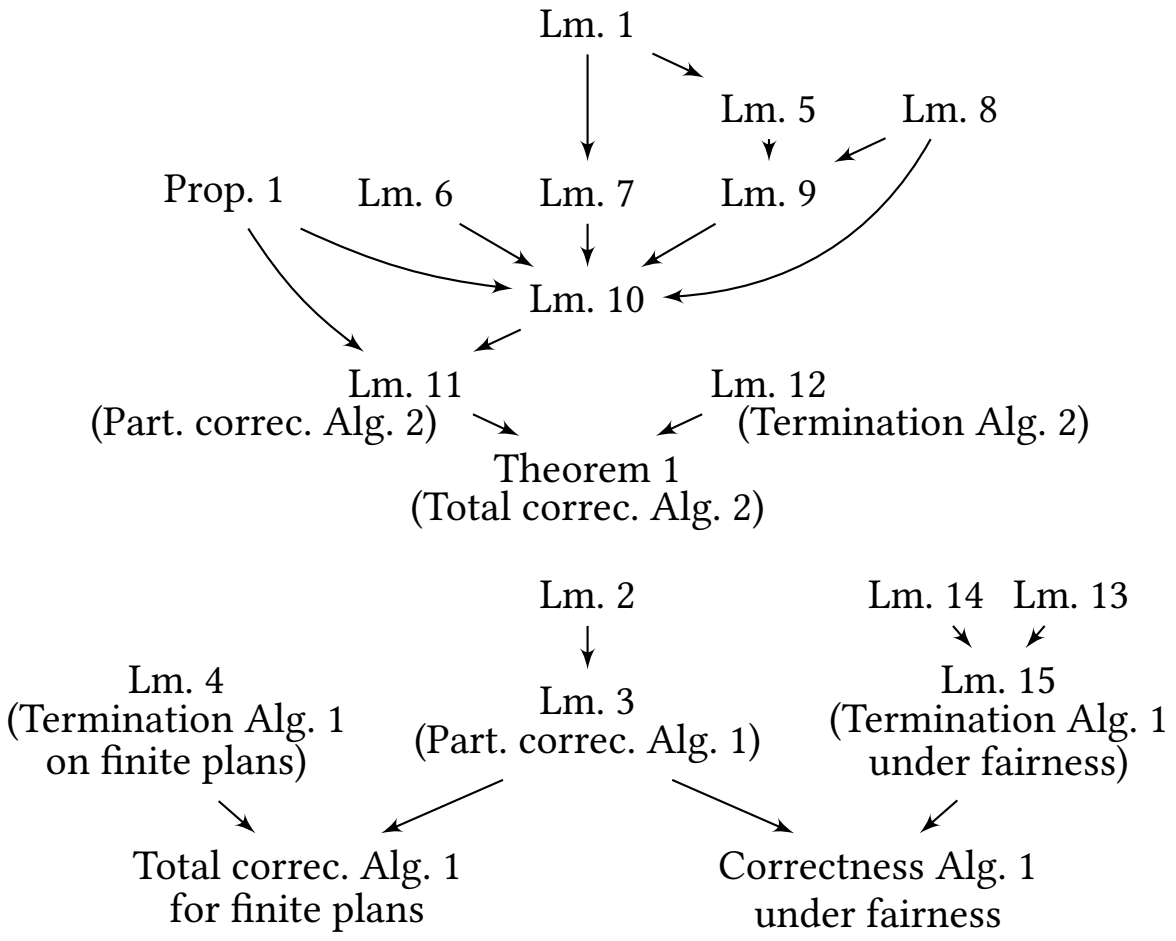

Figure~\ref{fig:lm-dep} summarizes the dependencies of each of the Lemmas and results in this paper.

\setcounter{lemma}{\getrefnumber{lemma:detA}-1}
\begin{lemma}
\lemmadetA
\end{lemma}

\begin{proof}
  Let $\nfa$ and $\dfa$ be as in the lemma. We show the property by induction on the length of $w$. For $w=\epsilon$ the statement reduces to $\hat{s}_{\mathit{init}}=\{\sinit\}$, what is true by Definition \ref{def:dfa}. Assume now $w\in\Sigma^*$ with $\hat{\delta}^*(\hat{s}_{\mathit{init}},w)=\delta^*(\sinit,w)$, and let $a \in\Sigma$. Then by Definition \ref{def:nfa_syntax} $\hat{\delta}^*(\hat{s}_{\mathit{init}},wa)$ equals to
  $\hat{\delta}(\hat{\delta}^*(\hat{s}_{\mathit{init}},w),a)$, which is by assumption
  $\hat{\delta}(\delta^*(\sinit,w),a)$, and thus by Definition \ref{def:dfa} it equals to
  $\delta^*(\sinit,wa)$, what was to be shown.
\end{proof}

\newcommand{\lemmadetB}{Assume an NFA $\nfa$ and its determinization $\dfa$. Then $\lang(\nfa)=\lang(\dfa)$.}
\setcounter{lemma}{\getrefnumber{lemma:unfair}}
\begin{lemma}[\cite{HopcroftMU2007}]
  \label{lemma:detB}
\lemmadetB
\end{lemma}



\setcounter{lemma}{\getrefnumber{lemma:inv}-1}
\begin{lemma}
\lemmainv
\end{lemma}

\begin{proof}
  Assume an execution of Algorithm \ref{alg:exec}, and let $\nfa_0$, $a_k$, $w_k$, $s_k$ and $\plan_k$ be as in the lemma. 
We show the statement per induction over the number of loop iterations.
\\[0.5ex]\indent
Initially for $k=0$, $s_0=\sinit$ and $\plan_0$ is a plan for $\nfa_0$ by the input requirement. Then $s_0=\sinit\in\delta^*(\sinit,\epsilon)=\{\sinit\}$ and $\plan_0=\{w\in\Sigma^*\suchthat w\in\plan_0\}$. Furthermore, since $\plan_0$ is a plan for $\nfa_0$, we know that $\emptyset\not=\plan_0\subseteq\lang(\nfa_0)$, and thus there is a $w\in\plan_0$ with either $w=\epsilon$ or $\first(w)\in \delta(\sinit)$.  
\\[0.5ex]\indent
For the inductive step, assume that the statement holds for some $k\in\N$ and we enter the $k$th loop iteration.
Then $a_{k}$ is an element from $\{\first(w)\suchthat w\in\plan_{k-1}\}\cap (\delta(s_{k-1})\cup\{\epsilon\})$, which is by assumption not empty. If $a_{k}=\epsilon$, then $w_k=w_{k-1}$, $s_k=s_{k-1}$ and $\plan_k=\plan_{k-1}$ and the statement holds.
\\[1ex]
\noindent \textit{(i)} Otherwise, $a_k\in\delta(s_{k-1})$ and $s_k\in\delta(s_{k-1},a_k)$, and with the induction assumption $s_{k-1}\in\delta^*(\sinit,w_{k-1})$ we get $s_k\in\delta(s_{k-1},a_k)\subseteq\delta(\delta^*(\sinit,w_{k-1}),a_k)=\delta^*(\sinit,w_k)$.
\\[1ex]
\noindent \textit{(ii)} Furthermore, by assumption $\plan_{k-1}=\{w\in\Sigma^*\suchthat w_{k-1}w\in\plan_0\}$, and thus $\plan_k=\{w\in\Sigma^*\suchthat a_kw\in\plan_{k-1}\}=\{w\in\Sigma^*\suchthat w_kw\in\plan_0\}$.
\\[1ex]
%
\noindent \textit{(iii)} Finally, note that if $w_{k-1}\in\plan_0$ then $\epsilon\in\plan_{k-1}$, and thus $\epsilon\in\{\first(w)\suchthat w\in\plan_{k-1}\}$. Otherwise, by assumption $\{\first(w)\suchthat w\in\plan_{k-1}\}\cap\delta(s_{k-1})\not=\emptyset$ contains at least one $a_k\in\Sigma$ with $w_{k-1}a_k=w_k\in\prefixes(\plan_0)$. From $w_k\in\prefixes(\plan_0)$ and $s_k\in\delta^*(\sinit,w_k)$, with condition \Ptwo for the plan $\plan_0$ we conclude the existence of some $w\in\Sigma^*$ with $w_kw\in\plan_0$ (i.e., $w\in\plan_k$) and $\delta^*(s_k,w)\not=\emptyset$ (implying that either $w=\epsilon$ or $\first(w)\in\delta(s_k)$).
\end{proof}

\setcounter{lemma}{\getrefnumber{lemma:basic_term}-1}
\begin{lemma}
\lemmatermin
\end{lemma}

\begin{proof}
  Assume that Alg.~\ref{alg:exec} with input NFA $\nfa_0=(S,\sinit,\Sigma,\delta,F)$ and plan $\plan_0$ terminates after the $k$th iteration. Then $a_k=\epsilon\in\{\first(w)\suchthat w\in\plan_{k-1}\}$, i.e., $\epsilon\in\plan_{k-1}$, and with Lemma \ref{lemma:inv} (ii) we get $w_{k-1}\in\plan_0$. Furthermore, Lemma \ref{lemma:inv} (i) tells us $s_{k-1}\in\delta^*(\sinit,w_{k-1})$. Since $\plan_0$ is a plan for the input NFA $\nfa_0$, condition \Pone assures $\delta^*(\sinit,w_{k-1})\subseteq F$, i.e., $s_k=s_{k-1}$ is a final state of $\nfa_0$.
\end{proof}

\setcounter{lemma}{\getrefnumber{lemma:finite_term}-1}
\begin{lemma}
\lemmafiniteterm
\end{lemma}

\begin{proof}
Assume an input plan $\plan_0$ of finite size. Then the maximal length of the words in $\plan_0$ is a well-defined number. Starting with $\plan=\plan_0$, the length of the longest word in $\plan$ decreases by at least one in each loop iteration. Since the length of words is non-negative, the algorithm must terminate after a finite number of loop iterations.
\end{proof}


\setcounter{lemma}{\getrefnumber{lemma:p1}-1}
\begin{lemma}
  \lemmapone
\end{lemma}

\begin{proof}
  Let $\nfa=(S,\sinit,\Sigma,\delta,F)$ and $\dfa_{\Pone}=(\hat{S},\hat{s}_{\mathit{init}},\Sigma,\hat{\delta},\hat{F})$ be as in the lemma. From Lemma \ref{lemma:detB} and Definition \ref{def:p1_restriction} we conclude $\lang(\dfa_{\Pone})\subseteq \lang(\nfa)$.
\\[0.5ex]
\indent  We show that $\lang(\dfa_{\Pone})$ satisfies condition \Pone. Let $w\in\lang(\dfa_{\Pone})$ and $s\in\delta^*(\sinit,w)$.
%
Since $w\in\lang(\dfa_{\Pone})$ and $\dfa_{\Pone}$ is deterministic, there is a unique state $\hat{s}=\hat{\delta}^*(\hat{s}_{\mathit{init}},w)$ in $\dfa_{\Pone}$.
  By Lemma \ref{lemma:detA} we have $\hat{s}=\delta^*(\sinit,w)$. Since $\hat{s}$ is final in $\dfa_{\Pone}$, by Definition \ref{def:p1_restriction}, we have $\hat{s}\subseteq F$, and with $s\in\hat{s}$ we get $s\in F$.
\\[0.5ex]
\indent We show that $\lang(\dfa_{\Pone})$ is maximal. Assume $w\in\lang(\nfa)$ such that $\delta^*(\sinit,w)\subseteq F$. Then by Lemma \ref{lemma:detA} we get $\hat{s}=\hat{\delta}^*(\hat{s}_{\mathit{init}},w)=\delta^*(\sinit,w)\subseteq F$ and by Definition \ref{def:dfa} $\hat{s}\in\hat{F}$ is final, i.e., $w\in\lang(\dfa_{\Pone})$.
\end{proof}


\setcounter{lemma}{\getrefnumber{lemma:loop-invariant}-1}
\begin{lemma}
  \lemmaloopinvariant{lemma:loop-invariant:dummy:i}{lemma:loop-invariant:dummy:ii}{lemma:loop-invariant:dummy:iii}
\end{lemma}
\begin{proof}
  In addition to the notations introduced in the lemma,
  let $\lang_{\Pone}$ and $\lang_{\Ptwo}$ denote the \Pone- respectively the \Ptwo-language of $\nfa$, and analogously $\lang_{\Pone}'$ and $\lang_{\Ptwo}'$ for $\nfa'$.

  \smallskip    
  \noindent\textit{\ref{lemma:loop-invariant:i}}
  To prove this part, it is sufficient to show that if $\lang(\nfa)$ satisfies condition \Pone in $\nfa$, then $\lang(\nfa')$ also satisfies condition \Pone in $\nfa'$. Note that this implies also maximality, since then $\lang_{\Pone}'=\lang(\nfa')$.
  So let $w\in\lang(\nfa')$. Since $\delta'\subseteq\delta$, $w\in\lang(\nfa)$ and $\delta'^*(s_{\mathit{init}},w)\subseteq\delta^*(s_{\mathit{init}},w)\subseteq F$ where the last inclusion is a consequence of $\lang(\nfa)$ being the \Pone-language of $\nfa$.


  \smallskip
  \noindent\textit{\ref{lemma:loop-invariant:ii}}
  We show that for any $s,s'\in S$ and any $w\in\lang_s'$, if $\lang_s'\cap\lang_{s'}'\not=\emptyset$ then also $w\in\lang_{s'}'$. By symmetry, also $\lang_s'=\lang_{s'}'$.
  \\[0.5ex]
  \noindent 
  So assume $s,s'\in S$ with $\lang_s'\cap\lang_{s'}'\not=\emptyset$ and let $w=a_1\ldots a_n\in\lang_s'$ for some $n\in\mathbb{N}$. We need to show $w\in\lang_{s'}'$.\\[0.5ex]
\indent Recognize that for any $w'\in\lang'_s\cap\lang'_{s'}\neq\emptyset$ we have that $s,s'\in\delta'^*(\sinit,w')$, hence, $s,s'\in\delta^*(\sinit,w')$, thus $\lang_s\cap\lang_{s'}\not=\emptyset$ and by assumption $\lang_s=\lang_{s'}$. According to the definition of $\closure(\overline{S}_F)$, this directly implies
  \begin{equation}\label{eq:invariance:closure}
    s\in\closure(\overline{S}_F)\quad \textit{ iff }\quad s'\in\closure(\overline{S}_F).
  \end{equation}
  Since $w\in\lang_s'$ by its choice, we conclude $s\in\delta'^*(\sinit,w)\subseteq\delta^*(\sinit,w)$, and since $\lang_s=\lang_{s'}$ also $s'\in\delta^*(\sinit,w)$.
  As a consequence, there is an execution $s_0' a_1 s_1'\ldots a_ns_n'$ in $\nfa$ from $s_0'=\sinit$ to $s_n'=s'$.
  Suppose $s'\notin\delta'^*(\sinit,w)$, then exists $0<i\leq n$ such that $s_i'\notin\delta'(s_{i-1},a_i)$ and hence, by the definition of $\delta'$, $s'_i\in\closure(\overline{S}_F)$.  Let $w_i=a_1\ldots a_i$ and note that $s'_i\in\delta^*(\sinit,w_i)$.  By~(\ref{eq:invariance:closure}), this implies that $\delta^*(\sinit,w_i)\subseteq\closure(\overline{S}_F)$ and hence $\delta'^*(\sinit,w_i)=\emptyset$ by the definition of $\delta'$.  Since $w_i\leq w$, this contradicts the assumption that $s\in\delta'^*(\sinit,w)$, thus proving $\lang'_s\subseteq\lang'_{s'}$.  

  \smallskip
  \noindent\textit{\ref{lemma:loop-invariant:iii}} We divide this statement in three parts and show that:
  \begin{enumerate}[\it({iii}.a)]
    \setlength{\itemsep}{0ex}
    \setlength{\itemindent}{1.5em}
  \item\label{lemma:loop-invariant:iii:a}%
    $\lang_{\Ptwo}\subseteq\lang(\nfa')\stackrel{\textit{\footnotesize showed in }(i)}{=}\lang'_{\Pone}$;
  \item\label{lemma:loop-invariant:iii:b}%
    $\lang'_{\Ptwo}\subseteq\lang_{\Ptwo}$; and
  \item\label{lemma:loop-invariant:iii:c}%
    $\lang_{\Ptwo}\subseteq\lang'_{\Ptwo}$.
  \end{enumerate}


  \noindent\textit{\ref{lemma:loop-invariant:iii:a}} By contradiction, suppose $w\in\lang_{\Ptwo}\setminus\lang(\nfa')$.  This means that $w\in\lang(\nfa)$ but $w\notin\lang(\nfa')$.  This can only happen if a transition from $\delta$ was removed in $\delta'$ along at least one final execution of the word $w$.  Then, by the definition of $\delta'$, there must exist a prefix $w_1\in\Sigma^*$ of $w=w_1w_2$ such that $s\in\delta^*(\sinit,w_1)$ and $s\in\closure(\overline{S}_F)$.

On the one hand, by the definition of $\closure(\overline{S}_F)$ there exists $s'\in  S_{\mathit{reach}} \cap \overline{S}_F$ with $\lang_s=\lang_{s'}$. Assume such an $s'$ and recognize that $s\in\delta^*(\sinit,w_1)$ and $\lang_s=\lang_{s'}$ implies $s'\in\delta^*(\sinit,w_1)$. From $s'\in \overline{S}_F$ we conclude that for any $w_2'\in\Sigma^*$ it holds true that $\delta^*(s',w_2')\cap F=\emptyset$~(*).

On the other hand, since $\lang_{\Ptwo}$ is the \Ptwo-language of $\nfa$, $w_1$ is a prefix of $w=w_1w_2\in \lang_{\Ptwo}$ and $s'\in\delta^*(\sinit,w_1)$, there must exist a suffix $w_2'$ with $w_1w_2'\in \lang_{\Ptwo}$ and $\delta^*(s',w_2')\not=\emptyset$ (**). We further recall that $\lang_{\Ptwo}\subseteq \lang_{\Pone}$ by the definition of a \Ptwo-language, and thus $w_1w_2'\in\lang_{\Pone}$ assures $\delta^*(s',w_2')\subseteq\delta^*(\sinit,w_1w_2')\subseteq F$ (***).

Now, from (**) we derive the existence of a state in $\delta^*(s',w_2')$, which is not in $F$ by (*), but in $F$ by (***), which is a contradiction.

  \noindent\textit{\ref{lemma:loop-invariant:iii:b}} We show first that for all $w=a_1\ldots a_n\in\Sigma^*$,
  \begin{equation}\label{eq:delta:deltaprime}
    \textit{if } {\delta'}^*(\sinit,w)\neq\emptyset\textit{, then }\delta^*(\sinit,w)={\delta'}^*(\sinit,w).
  \end{equation}
%
  The case of $\delta'^*(\sinit,w)\subseteq\delta^*(\sinit,w)$ is immediate.  Suppose that ${\delta'}^*(\sinit,w)\neq\emptyset$ and $s\in\delta^*(\sinit,w)$.  Then there is an execution $s_0a_1s_1\ldots a_ns_n$ with $\sinit=s_0$ and $s_n=s$ that witnesses it.  If $s\notin\delta'^*(\sinit,w)$ then, by the definition of $\delta'$, there is some $0<i\leq n$ such that $s_i\in\delta(s_{i-1},a_i)$ and $s_i\in\closure(\overline{S}_F)$.
  By~(\ref{eq:invariance:closure}), this implies that $\delta^*(\sinit,w_i)\subseteq\closure(\overline{S}_F)$, where $w_i=a_1\ldots a_i$, and hence $\delta'^*(\sinit,w_i)=\emptyset$.  Since $w_i\leq w$, this contradicts the assumption that ${\delta'}^*(\sinit,w){\neq}\emptyset$.
  \\[0.5ex]\indent
  We show now that $\lang_{\Ptwo}'\subseteq\lang_{\Ptwo}$, by showing that $\lang_{\Ptwo}'\subseteq\lang_{\Pone}$ and that $\lang_{\Ptwo}'$ satisfies condition $\Ptwo$ in $\nfa$.  For the first statement, notice that $\lang_{\Ptwo}'\subseteq\lang(\nfa')\subseteq\lang(\nfa)=\lang_{\Pone}$.  For the last statement, we prove that if $w\in\lang_{\Ptwo}'$ then for each $w_1\leq w$ and each $s\in\delta^*(\sinit,w_1)$ there is a $w_2\in\Sigma^*$ with $w_1w_2\in\lang_{\Ptwo}'$ and $\delta^*(s,w_2)\not=\emptyset$.
\\[0.5ex]\indent
  Let $w\in\lang_{\Ptwo}'$, $w_1\leq w$ and $s\in\delta^*(\sinit,w_1)$.
  From (\ref{eq:delta:deltaprime}) we infer $s\in{\delta'}^*(\sinit,w_1)$ and, since $\lang_{\Ptwo}'$ is the \Ptwo-language of $\nfa'$, there is a $w_2\in\Sigma^*$ with $w_1w_2\in\lang_{\Ptwo}'$ and ${\delta'}^*(s,w_2)\not=\emptyset$. From $\delta'\subseteq\delta$ we get $\delta^*(s,w_2)\not=\emptyset$.

  \smallskip  
  \noindent\textit{\ref{lemma:loop-invariant:iii:c}} To show that $\lang_{\Ptwo}\subseteq\lang'_{\Ptwo}$, using \ref{lemma:loop-invariant:iii:a} it suffices to show that $\lang_{\Ptwo}$ satisfies condition \Ptwo in $\nfa'$.
%
  %
  \\[0.5ex]\indent
  By contradiction, suppose that there are $w_1\in\prefixes(\lang_{\Ptwo})$ and $s\in\delta'^*(\sinit,w_1)$ such that for all $w_2\in\Sigma^*$ with $w_1w_2\in\lang_{\Ptwo}$, $\delta'^*(s,w_2)=\emptyset$.  Since $\lang_{\Ptwo}$ satisfies condition \Ptwo in $\nfa$ and $s\in\delta'^*(\sinit,w_1)=\delta^*(\sinit,w_1)$ (the last equality is due to (\ref{eq:delta:deltaprime})), there must exist $w_3\in\Sigma^*$ with $w_1w_3\in\lang_{\Ptwo}$ and $\delta^*(s,w_3)\neq\emptyset$.
  As a consequence, there is some prefix $w_4\leq w_3$ and a state $s'\in\delta^*(s,w_4)$ such that $s'\in\closure(\overline{S}_F)$.  Since  $s'\in\delta^*(\sinit,w_1w_4)$, by~(\ref{eq:invariance:closure}) $\delta^*(\sinit,w_1w_4)\subseteq\closure(\overline{S}_F)$. By the definition of $\delta'$, this implies $\delta'^*(\sinit,w_1w_3)=\emptyset$ which, by~\ref{lemma:loop-invariant:iii:a}, contradicts the fact that $w_1w_3\in\lang_{\Ptwo}\subseteq\lang(\nfa')$.
\end{proof}


\setcounter{lemma}{\getrefnumber{lemma:nfa-p1:states-partition}-1}
\begin{lemma}
  \lemmanfaponestatespartition{dummy:i}{dummy:ii}{dummy:iii}{dummy:iv}
\end{lemma}
\begin{proof}
  Note that by Lemma~\ref{lemma:detA}, $\delta^*(s_{\mathit{init}},w) = \hat{\delta}^*(\hat{s}_{\mathit{init}},w)$ for all $w\in\Sigma^*$.  As a consequence of the composition,
  \begin{enumerate}[(a)]
    \setlength{\itemsep}{0ex}
  \item\label{lemma:nfa-p1:states-partition:a}%
    if $(s,\hat{s})\in\prodelem{\delta}^*((s_{\mathit{init}},\hat{s}_{\mathit{init}}),w)$ then $s\in\hat{s}$, and
  \item\label{lemma:nfa-p1:states-partition:b}%
    if $s\in\hat{s}=\hat{\delta}(\hat{s}_{\mathit{init}},w)$ then $(s,\hat{s})\in\prodelem{\delta}^*((s_{\mathit{init}},\hat{s}_{\mathit{init}}),w)$.
  \end{enumerate}
  To prove~\ref{lemma:nfa-p1:states-partition:i}, take $(s,\hat{s}),(s',\hat{s}')\in{S\times\hat{S}}$ with $s'\in\hat{s}'$ and $\hat{s}=\hat{s}'$.  For $w\in\Sigma^*$, suppose that $(s,\hat{s})\in\prodelem{\delta}^*((s_{\mathit{init}},\hat{s}_{\mathit{init}}),w)$.
  Then, $s\in\delta^*(s_{\mathit{init}},w)$ and $\hat{s}=\hat{\delta}^*(\hat{s}_{\mathit{init}},w)=\hat{s}'$ (last equality is by assumption).  Now, by~\ref{lemma:nfa-p1:states-partition:b}, $(s',\hat{s}')\in\prodelem{\delta}^*((s_{\mathit{init}},\hat{s}_{\mathit{init}}),w)$, which proves this part.
  \\[0.5ex]\indent
  For~\ref{lemma:nfa-p1:states-partition:ii}, let $w\in\Sigma^*$ and suppose $(s,\hat{s}),(s',\hat{s}')\in\prodelem{\delta}^*((s_{\mathit{init}},\hat{s}_{\mathit{init}}),w)$.  Because of the composition and the fact that $\dfa_{\Pone}$ is deterministic, we have that $\hat{s}=\hat{\delta}^*(\hat{s}_{\mathit{init}},w)=\hat{s}'$.
  \\[0.5ex]\indent
  %
  For~\ref{lemma:nfa-p1:states-partition:iii}, take $(s,\hat{s}),(s',\hat{s}')\in{S\times\hat{S}}$ and $w\in\Sigma^*$ and suppose $w\in\lang_{(s,\hat{s})}\cap\lang_{(s',\hat{s}')}$.  That is, $(s,\hat{s}),(s',\hat{s}')\in\prodelem{\delta}^*((s_{\mathit{init}},\hat{s}_{\mathit{init}}),w)$.  Because of~\ref{lemma:nfa-p1:states-partition:ii}, $\hat{s}=\hat{s}'$, and by~\ref{lemma:nfa-p1:states-partition:b}, $s'\in\hat{s}'$.  Then, by~\ref{lemma:nfa-p1:states-partition:i}, for all $w'\in\Sigma^*$, if $(s,\hat{s})\in\prodelem{\delta}^*((s_{\mathit{init}},\hat{s}_{\mathit{init}}),w')$ then $(s',\hat{s}')\in\prodelem{\delta}^*((s_{\mathit{init}},\hat{s}_{\mathit{init}}),w')$, which implies that $\lang_{(s,\hat{s})}\subseteq\lang_{(s',\hat{s}')}$. By a symmetric reasoning,  $\lang_{(s',\hat{s}')}\subseteq\lang_{(s,\hat{s})}$, yielding the desired result.
  \\[0.5ex]\indent
  Finally, for (\dag) in~\ref{lemma:nfa-p1:states-partition:iv}, suppose $\hat{s}=\hat{s}'$ and assume there is some $w\in\lang_{(s,\hat{s})}$, that is, $(s,\hat{s})\in\prodelem{\delta}^*((s_{\mathit{init}},\hat{s}_{\mathit{init}}),w)$.  By~\ref{lemma:nfa-p1:states-partition:i}, also $(s',\hat{s}')\in\prodelem{\delta}^*((s_{\mathit{init}},\hat{s}_{\mathit{init}}),w)$, that is $w\in\lang_{(s',\hat{s}')}$.  Hence, by~\ref{lemma:nfa-p1:states-partition:iii}, $\lang_{(s,\hat{s})}=\lang_{(s',\hat{s}')}$.  If such $w$ does not exist, then by a symmetric reasoning, $\lang_{(s,\hat{s})}=\lang_{(s',\hat{s}')}=\emptyset$. For (\ddag), let $w\in\lang_{(s,\hat{s})}$.  Then $(s,\hat{s}),(s',\hat{s}')\in\prodelem{\delta}^*((s_{\mathit{init}},\hat{s}_{\mathit{init}}),w)$ and by~\ref{lemma:nfa-p1:states-partition:ii}, $\hat{s}=\hat{s}'$.
\end{proof}

\setcounter{lemma}{\getrefnumber{lemma:lang-nfa-p1:is-p1-lang}-1}
\begin{lemma}
\lemmanfaponeisponelang
\end{lemma}
\begin{proof}
  Notice that $\lang(\nfa_{\Pone})=\lang(\nfa\times\dfa_{\Pone})=\lang(\dfa_{\Pone})$ and that for any $w\in\Sigma^*$, if $(s,\hat{s})\in\prodelem{\delta}^*((s_{\mathit{init}},\hat{s}_{\mathit{init}}),w)$, then $s\in\hat{s}$.  In particular, if $\hat{s}\in\hat{F}'$ then $s\in F$ as a consequence of Def.~\ref{def:p1_restriction}.  Therefore, $\lang(\dfa_{\Pone})$ is the \Pone-language of $\nfa_{\Pone}$.
\end{proof}

\setcounter{lemma}{\getrefnumber{lemma:p2-lang-in-nfa-and-nfa-p1}-1}
\begin{lemma}
  \lemmaptwolanginnfaandnfapone
\end{lemma}
\begin{proof}
  By Def.~\ref{def:p2_language}, we need to show that
  \begin{enumerate}[(i)]
  \item\label{lemma:p2-lang-in-nfa-and-nfa-p1:i}%
    $\lang_{\Ptwo}$ is a subset of the $\Pone$-language of $\nfa_{\Pone}$,
  \item\label{lemma:p2-lang-in-nfa-and-nfa-p1:ii}%
    $\lang_{\Ptwo}$ satisfies condition \Ptwo on $\nfa_{\Pone}$, and
  \item\label{lemma:p2-lang-in-nfa-and-nfa-p1:iii}%
    $\lang_{\Ptwo}$ is maximal for $\nfa_{\Pone}$.
  \end{enumerate}

  \noindent\ref{lemma:p2-lang-in-nfa-and-nfa-p1:i}~
  Since $\lang_{\Ptwo}$ is the \Ptwo-language of $\nfa$ and $\dfa_{\Pone}$ is its \Pone-determinization, by Def.~\ref{def:p2_language} and Lemmas~\ref{lemma:p1} and~\ref{lemma:lang-nfa-p1:is-p1-lang}, $\lang_{\Ptwo}\subseteq\lang(\dfa_{\Pone})=\lang(\nfa_{\Pone})$.
  \\[0.5ex]
  \noindent\ref{lemma:p2-lang-in-nfa-and-nfa-p1:ii}~
  We now check that $\lang_{\Ptwo}$ satisfies condition \Ptwo on $\nfa_{\Pone}$.  Let $w\in\prefixes(\lang_{\Ptwo})$ and $(s,\hat{s})\in\prodelem{\delta}^*((s_{\mathit{init}},\hat{s}_{\mathit{init}}),w)$.  Because of the composition, $s\in\delta^*(s_{\mathit{init}},w)$ and hence there exists $w'\in\Sigma^*$ such that $ww'\in\lang_{\Ptwo}$ and $\delta^*(s,w')\neq\emptyset$.  Since $\lang_{\Ptwo}\subseteq\lang(\dfa_{\Pone})$ and $\dfa_{\Pone}$ is deterministic $\hat{\delta}^*(\hat{s},w')\neq\emptyset$.  By composition $\prodelem{\delta}^*((s,\hat{s}),w')\neq\emptyset$, proving this second part.
  \\[0.5ex]
  \noindent\ref{lemma:p2-lang-in-nfa-and-nfa-p1:iii}~
  To prove that $\lang_{\Ptwo}$ is the maximal set satisfying condition \Ptwo on $\nfa_{\Pone}$, we proceed as follows.  Suppose $\lang\subseteq\lang(\dfa_{\Pone})$ satisfies condition \Ptwo on $\nfa_{\Pone}$.  If we prove that $\lang$ also satisfies condition \Ptwo on $\nfa$, then we can conclude that $\lang\subseteq\lang_{\Ptwo}$ and hence the desired maximality is concluded.
  So suppose $w\in\prefixes(\lang)$ and $s\in\delta^*(s_{\mathit{init}},w)$.  Then, there must exist $\hat{s}=\hat{\delta}^*(\hat{s}_{\mathit{init}},w)$ and therefore $(s,\hat{s})\in\prodelem{\delta}^*((s_{\mathit{init}},\hat{s}_{\mathit{init}}),w)$.
  Because $\lang$ satisfies condition \Ptwo on $\nfa_{\Pone}$, there exists $w'\in\Sigma^*$ such that $ww'\in\lang$ and $\prodelem{\delta}^*((s,\hat{s}),w')\neq\emptyset$.  From the composition, $\delta^*(s,w')\neq\emptyset$ confirming that $\lang$ also satisfies condition \Ptwo on $\nfa$.
\end{proof}

\setcounter{lemma}{\getrefnumber{lemma:alg-p2:loop-invariant}-1}
\begin{lemma}
  \lemmaalgptwoloopinvariant
\end{lemma}
\begin{proof}
  Assume $\nfa_i=(S,\sinit,\Sigma,\delta_i,F)$ at the beginning of the $i$th iteration of the loop in the Lines~\ref{line:repeat}-\ref{line:loop-end} of Alg.~\ref{alg:p2}, with $S$, $\sinit$, $\Sigma$, and $F$ as in Line~\ref{line:nfaone}, $\delta_0$ as in Line~\ref{line:delta0}, and $\delta_{i+1}$ as in Line~\ref{line:deltaiplus1} for $i\geq 0$.
\\[0.5ex]\indent
  We first show that $\nfa_0$ is in the conditions of Lemma~\ref{lemma:loop-invariant}. Indeed, since $\nfa_0=\nfa_{\Pone}$, by Lemma~\ref{lemma:lang-nfa-p1:is-p1-lang}, $\lang(\nfa_0)$ is the \Pone-language of $\nfa_0$ and, by Lemma~\ref{lemma:nfa-p1:states-partition}.\ref{lemma:nfa-p1:states-partition:iii}, $\lang^0_{(s,\hat{s})}\cap\lang^0_{(s',\hat{s}')}\neq\emptyset$ implies $\lang^0_{(s,\hat{s})}=\lang^0_{(s',\hat{s}')}$. ($\lang^i_{(s,\hat{s})}$ is defined as in Lemma~\ref{lemma:loop-invariant} for each $\nfa_i$.)
  Besides, by Lemma~\ref{lemma:p2-lang-in-nfa-and-nfa-p1}, $\lang_{\Ptwo}$ is the \Ptwo-language of $\nfa_0$.
  This guarantees that, at entering the loop in Alg.~\ref{alg:p2}, $\nfa_i=\nfa_0$ is in the conditions of $\nfa$ in Lemma~\ref{lemma:loop-invariant}.
\\[0.5ex]\indent
  Now assume by induction that $\nfa_i$ is in the conditions of $\nfa$ in Lemma~\ref{lemma:loop-invariant} at the beginning of the $i$th loop iteration (Line~\ref{line:repeat}).  Note that $S_{\mathit{reach}}$, $S_F$, and $\overline{S}_F$ in Lines~\ref{line:Sreach}, \ref{line:SF}, and \ref{line:notSF} are defined just like in Lemma~\ref{lemma:loop-invariant}.  If we show that $\closure(\overline{S}_F)=\closurealg(\overline{S}_F)$, then the definition of $\delta_{i+1}$ agrees with that of $\delta'$. With all this, we can conclude that $\nfa_{i+1}$ satisfies~\ref{lemma:loop-invariant:i}, \ref{lemma:loop-invariant:ii} and~\ref{lemma:loop-invariant:iii} in Lemma~\ref{lemma:loop-invariant}, in particular, $\lang_{\Ptwo}$ is the $\Ptwo$-language of $\nfa_{i+1}$
\\[0.5ex]\indent
  So, we focus on proving that $\closure(\overline{S}_F)=\closurealg(\overline{S}_F)$.  So notice that $(t,\hat{t})\in\closure(\overline{S}_F)$ iff $\exists (t',\hat{t}')\in S_{\mathit{reach}} \cap \overline{S}_F.\,\lang^i_{(t,\hat{t})}=\lang^i_{(t',\hat{t}')}$ by definition of $\closure$. By Lemma~\ref{lemma:nfa-p1:states-partition}.\ref{lemma:nfa-p1:states-partition:iv}, this is equivalent to $\exists (t',\hat{t}')\in S_{\mathit{reach}} \cap \overline{S}_F.\, \hat{t}=\hat{t}'$ and by definition of $\closurealg$ in Line~\ref{line:closure}, this is equivalent to $(t,\hat{t})\in\closurealg(\overline{S}_F)$.
\\[0.5ex]\indent
  Finally, as $\lang_{\Ptwo}$ is the $\Ptwo$-language of $\nfa_i$ at exiting the loop, by Prop.~\ref{prop:reach-preseves-p2}, it is also the $\Ptwo$-language of the NFA $\nfa_{\Ptwo}$ defined in Line~\ref{line:return}.
\end{proof}

\setcounter{lemma}{\getrefnumber{lemma:lang-nfa-p2:sat-p2-in:nfa-p2}-1}
\begin{lemma}
  \lemmalangnfaptwosatptwoinnfaptwo
\end{lemma}
\begin{proof}
  By Lemma~\ref{lemma:alg-p2:loop-invariant}, it suffices to show that $\lang(\nfa_{\Ptwo})$ is the \Ptwo-language of $\nfa_\Ptwo$.  By Prop.~\ref{prop:reach-preseves-p2}, this is equivalent to show that $\lang(\nfa_i)$ is the \Ptwo-language of $\nfa_i=(S,\sinit,\Sigma,\delta_i,F)$ with the $\delta_i$ obtained at the exit of the loop (Line~\ref{line:loop-end}).  To prove this, it suffices to show that $\lang(\nfa_i)$ satisfies condition \Ptwo in $\nfa_i$.
  \\[0.5ex]\indent
  By contradiction suppose this is not the case, then there are $w\in\prefixes(\lang(\nfa_i))$ and $s\in\delta_i^*(\sinit,w)$ such that for all $w'\in\Sigma^*$ with $ww'\in\lang(\nfa_i)$, $\delta_i^*(s,w')=\emptyset$, which is equivalent to say that $\delta_i^*(s,w'')\cap F=\emptyset$ for all $w''\in\Sigma^*$.  This implies that $s\in\overline{S}_F$ and as a consequence $\closurealg(\overline{S}_F)\neq\emptyset$ contradicting the fact that $\delta_i=\delta_{i-1}$ at the exit of the loop.
\end{proof}


For termination under fairness, we will make use of the notion of strongly connected components in NFAs, which are maximal subsets of states that are mutually reachable from each other.

\begin{definition}
  \label{def:scc}
  Let $\nfa=(S,\sinit,\Sigma,\delta,F)$ be an NFA. A \emph{strongly connected component (SCC) of $\nfa$} is a maximal set $\scc\subseteq S$ such that for all $s,s'\in \scc$ there exists a word $w\in\Sigma^*$ such that $s'\in\delta^*(s,w)$. An SCC $\scc$ of $\nfa$ is \emph{trivial} iff $\scc=\{s\}$ for some $s\in S$ and $(s,a,s)\notin\delta$ for all $a\in\Sigma$. For an SCC $\scc$ of $\nfa$, its \emph{input states} are  $\sccin(\scc)=\{s'\in \scc \suchthat s'=\sinit \vee \exists s\in S\setminus \scc.\,\exists a\in\Sigma.\, s'\in\delta(s,a)\}$, and its \emph{output states} $\sccout(\scc)=\{s\in \scc.\,s\in F\vee \exists s'\in S\setminus \scc.\exists a\in\Sigma.\,s'\in\delta(s,a)\}$.
A \emph{bottom SCC of $\nfa$} is an SCC $\scc$ of $\nfa$ with $\sccout(\scc)\subseteq \scc$.
\end{definition}

Note that the only output states of a bottom SCC are its final states.

\setcounter{lemma}{\getrefnumber{lemma:fairA}-1}
\begin{lemma}
\lemmafairA
\end{lemma}

\begin{proof}
  Assume and NFA $\nfa=(S,\sinit,\Sigma,\delta,F)$ and a plan $\plan$ for $\nfa$.
  Let $\pi=s_0 a_1 s_1\ldots$ be an infinite execution of $\nfa$. If $\pi$ does not follow $\plan$, then $\pi$ is $\plan$-unfair by Definition \ref{def:fairA}. Thus let us assume that $\pi$ follows $\plan$, and let $n\in\N$ such that for all $s\in S$ and $a\in\delta(s)$, if $I_{s,a}$ is finite then $n\geq i$ for all $i\in I_{s,a}$. 
  \\[0.5ex]\indent
We construct the NFA $\nfa_n=(S,s_n,\Sigma,\delta_n,F)$ with $\delta_n=\{(s,a,s')\in\delta\suchthat \exists w\in\Sigma'.\, {a_1\ldots a_nwa\in\prefixes(\plan)} \land {s\in\delta^*(s_n,w)}\}$. Then the suffix $\pi_n=s_na_{n+1}s_{n+1}\ldots$ of $\pi$ is an infinite $\plan$-fair execution in $\nfa_n$.
\\[0.5ex]\indent
By construction, $\pi_n$ is infinite and if it visits a state then it does so infinitely often, and if it takes an action in a state then it does so infinitely often. Thus its execution resides within an SCC $\scc$ of $\nfa_n$. We show that $\pi_n$ visits \emph{each} state in that $\scc$ infinitely often. Let $\scc_{\inf}\subseteq \scc $ be the states in $\scc$ that are visited infinitely often in $\pi_n$. If $\scc \setminus \scc_{\inf}\not=\emptyset$ then, since $\scc $ is an SCC, there are $s\in \scc_{\inf}$, $a\in\delta_n(s)$, and $s'\in \delta_n(s,a)\setminus \scc_{\inf}$. However, since $s$ is visited infinitely often, the fairness condition \Fone assures that $a$ is executed infinitely often in $s$. Moreover, the fairness condition \Ftwo assures that under the infinitely many executions of $a$ in $s$, the state $s'$ is chosen as successor infinitely many times. Thus $s'\in \scc_{\inf}$, which contradicts our assumption that $s'\in\scc \setminus \scc_{\inf}$.
\\[0.5ex]\indent
We conclude that each state in $\scc $ is visited infinitely often in $\pi_n$. Since $\pi_n$ is assumed to be $\plan$-fair, $\scc$ cannot contain any final state (otherwise, a final state would be visited infinitely often, contradicting condition \Fone). Furthermore, $\scc$ can neither contain any non-final output state $s\in\sccout(\scc )$, because also $s$ would be visited infinitely often, and since it has an available action $a\in\delta_n(s)$ with $\delta_n(s,a)\cap \scc \not=\emptyset$, by the fairness conditions \Ftwo and \Fthree, $a$ would be executed in $\pi_n$ infinitely often, which implies by the fairness condition \Ftwo that a state $s'\in \delta_n(s,a)\setminus \scc $ is chosen as successor infinitely many times, which would leave the SCC, and by the maximality of SCCs, the states of $\scc $ could not be visited infinitely often.
\\[0.5ex]\indent
  We conclude that $\scc $ must be a reachable bottom SCC that does not contain any final states. However, since $\pi$ follows $\plan$, $a_1\ldots a_n$ is a prefix of some word in $\plan$, and condition $\Ptwo$ assures that as long as we follow the plan, each executable finite extension of $a_1\ldots a_n$ can be completed to a word in $\plan$, which by condition \Pone ends in a final state. Thus a final state is reachable from each reachable state of $\nfa_n$. Therefore, our assumption that $\pi_n$ is $\plan$-fair has led to a contradiction, i.e., $\pi_n$ must be $\plan$-unfair. We conclude that $\pi$ must be $\plan$-unfair.
\end{proof}

\noindent Relating the executions of the algorithm and those in $\nfa_{\Ptwo}$,
we observe that each execution of Algorithm \ref{alg:exec} has a unique matching execution in $\nfa_{\Ptwo}$.

\setcounter{lemma}{\getrefnumber{lemma:unique}-1}
\begin{lemma}
  \lemmaunique
\end{lemma}

\begin{proof}
Assume an execution of Algorithm \ref{alg:exec} that follows $\pi=s_0a_1\allowbreak s_1a_2\ldots$.
We show by induction over $n$ that for each finite prefix $s_0a_1s_1a_2\ldots s_n$ of $\pi$ there is a unique finite execution $s_0'a_1s_1'a_2\ldots s_n'$ in $\nfa_{\Ptwo}$ with $s_i'=(s_i,\hat{s}_i)\in S_{\Ptwo}$ for all $i\in\N$.
\\[0.5ex]\indent
For the base case $n=0$, $s_0=\sinit$ and $s_0'=(\sinit,\{\sinit\})$ is unique.
\\[0.5ex]\indent
Assume the statement for some $n\in\N$, and let $s_0'a_1s_1'a_2\ldots s_n'$ with $s_i'=(s_i,\hat{s}_i)\in S_{\Ptwo}$ for $i\in\{0,\ldots,n\}$ be the unique finite execution in $\nfa_{\Ptwo}$ that matches $s_0a_1s_1a_2\ldots s_n$. 
Then by Definition \ref{def:comp}, the successors $\delta_{\Ptwo}(s_n',a_{n+1})$ of $s_n'$ in $\nfa_{\Ptwo}$ under $a_{n+1}$ are  those $(s,\hat{s})$ for which $s\in\delta(s_n,a_{n+1})$ and $\hat{s}\in\delta_{\Pone}(\hat{s_n}, a_{n+1})$. Since Definition \ref{lemma:fairB} requires $s=s_{n+1}$ and $\dfa_{\Pone}$ is deterministic, $(s,\hat{s})$ is unique.
\end{proof}

\setcounter{lemma}{\getrefnumber{lemma:unfair}-1}
\begin{lemma}
  \lemmaunfair
\end{lemma}

\begin{proof}
  Assume an infinite execution of the algorithm that follows $s_0a_1s_1a_2\ldots$, and notice that $a_1\ldots a_i\in\prefixes(\plan)$ for each $i\in\N$.
  By Lemma \ref{lemma:unique} there is a unique infinite execution $s_0'a_1s_1'a_2\ldots$ in $\nfa_{\Ptwo}$ that matches $s_0a_1s_1a_2\ldots$.
  Furthermore, Lemma \ref{lemma:fairA} implies that this execution is $\plan$-unfair.
  Thus by Definition \ref{def:fairB}, the infinite execution of Algorithm \ref{alg:exec} following $s_0a_1s_1a_2\ldots$ is unfair.
\end{proof}

\FloatBarrier
\section{Addenda to the experimental results}

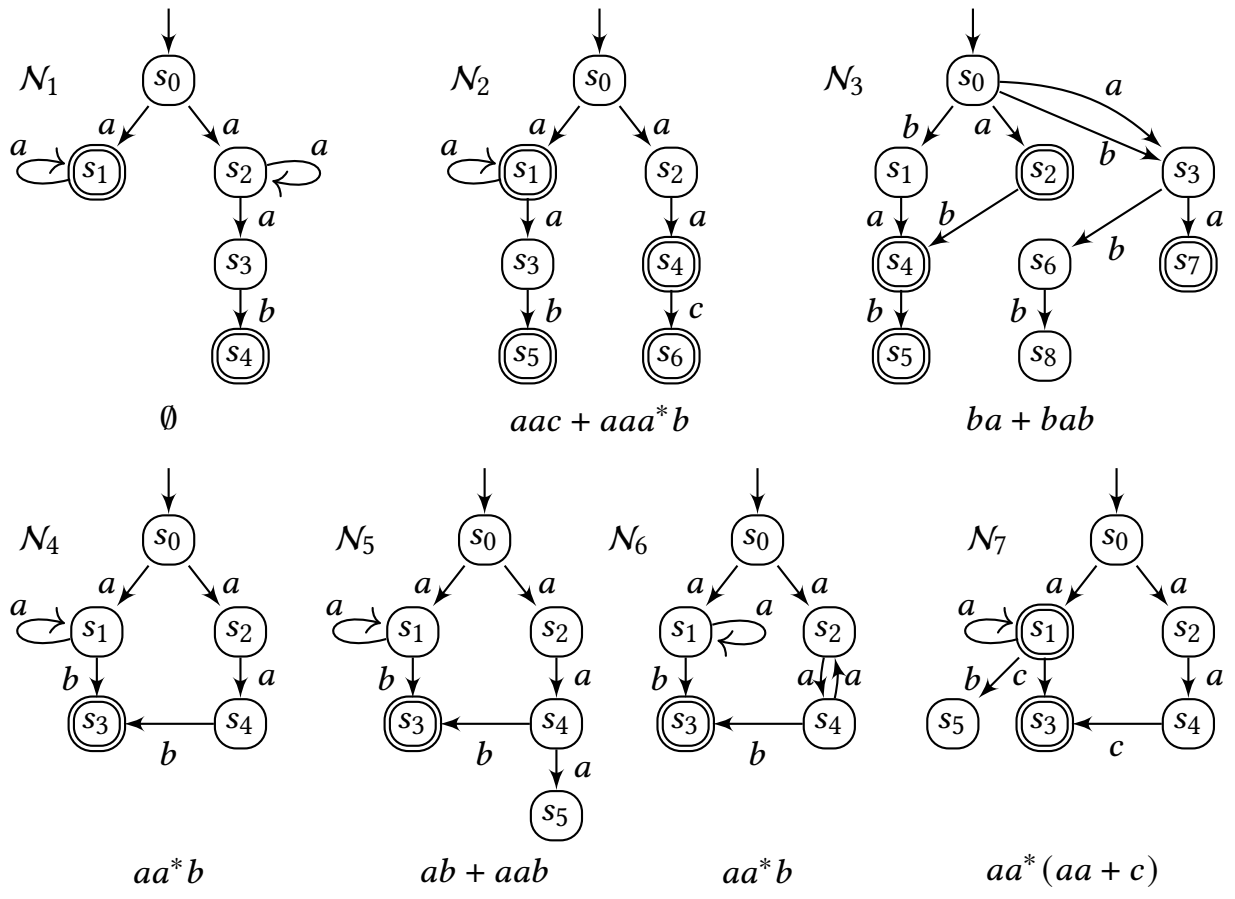
\begin{figure}[htbp]
    \centering
    \begin{tikzpicture}[font=\scriptsize, scale=0.95] 
      \tikzset{%
        nonfinal/.style={%
          draw,rectangle,rounded corners,inner sep=2pt,minimum size=2.4ex
        }
      }
      \tikzset{%
        final/.style={%
          draw,rectangle,rounded corners,double,inner sep=2pt,minimum size=2.4ex
        }
      }
      \begin{scope}
        \node[nonfinal] (s0) at (0,0) {$s_0$};
        \node[final] (s1) at (-0.5,-0.64) {$s_1$};
        \node[nonfinal] (s2) at (0.5,-0.64) {$s_2$};
        \node[nonfinal] (s3) at (0.5,-1.28) {$s_3$};
        \node[final] (s4) at (0.5,-1.92) {$s_4$};
        
        \draw[-latex'] (0,0.5) -- (s0);
        
        \path[-latex']
        (s0) edge node[left] {$a$} (s1)
        (s0) edge node[right] {$a$} (s2)
        (s1) edge[loop left] node[above] {$a$} ()
        (s2) edge[loop right] node[above] {$a$} ()
        (s2) edge node[right] {$a$} (s3)
        (s3) edge node[right] {$b$} (s4);
        
        \node at (-0.9,0) {$\nfa_1$};
      \end{scope}

      \begin{scope}[xshift=3cm]
        
        \node[nonfinal] (s0) at (0,0) {$s_0$};
        \node[final] (s1) at (-0.5,-0.64) {$s_1$};
        \node[nonfinal] (s2) at (0.5,-0.64) {$s_2$};
        \node[nonfinal] (s3) at (-0.5,-1.28) {$s_3$};
        \node[final] (s4) at (0.5,-1.28) {$s_4$};
        \node[final] (s5) at (-0.5,-1.92) {$s_5$};
        \node[final] (s6) at (0.5,-1.92) {$s_6$};
        
        \draw[-latex'] (0,0.5) -- (s0);
        
        \path[-latex']
        (s0) edge node[left] {$a$} (s1)
        (s0) edge node[right] {$a$} (s2)
        (s1) edge[loop left] node[above] {$a$} ()
        (s1) edge node[right] {$a$} (s3)
        (s2) edge node[right] {$a$} (s4)
        (s3) edge node[right] {$b$} (s5)
        (s4) edge node[right] {$c$} (s6);

        \node at (-0.9,0) {$\nfa_2$};
      \end{scope}
      \begin{scope}[xshift=5.6cm]
      
        \node[nonfinal] (s0) at (0,0) {$s_0$};
        \node[nonfinal] (s1) at (-0.5,-0.64) {$s_1$};
        \node[final] (s2) at (0.5,-0.64) {$s_2$};
        \node[nonfinal] (s3) at (1.5,-0.64) {$s_3$};
        \node[final] (s4) at (-0.5,-1.28) {$s_4$};
        \node[final] (s5) at (-0.5,-1.92) {$s_5$};
        \node[nonfinal] (s6) at (0.5,-1.28) {$s_6$};
        \node[final] (s7) at (1.5,-1.28) {$s_7$};
        \node[nonfinal] (s8) at (0.5,-1.92) {$s_8$};
        
        \draw[-latex'] (0,0.5) -- (s0);
        
        \path[-latex']
        (s0) edge node[left] {$b$} (s1)
        (s0) edge node[left] {$a$} (s2)
        (s0) edge[bend left = 20] node[right,yshift=2] {$a$} (s3)
        (s0) edge node[left,xshift=10,yshift=-5] {$b$} (s3)
        (s1) edge node[left] {$a$} (s4)
        (s2) edge node[left,yshift=1] {$b$} (s4)
        (s4) edge node[left] {$b$} (s5)
        (s3) edge node[below] {$b$} (s6)
        (s6) edge node[left] {$b$} (s8)
        (s3) edge node[right] {$a$} (s7);

        \node at (-0.9,0) {$\nfa_3$};
        
      \end{scope}

      \begin{scope}[xshift=0cm,yshift=-2.35cm]
        \node at (0,0) {$\emptyset$};
      \end{scope}
      \begin{scope}[xshift=3cm,yshift=-2.35cm]
        \node at (0,0) {$aac+aaa^*b$};
      \end{scope}
      \begin{scope}[xshift=6cm,yshift=-2.35cm]
        \node at (0,0) {$ba+bab$};
      \end{scope}

      \begin{scope}[xshift=0,yshift = -3.2cm]
      
        \node[nonfinal] (s0) at (0,0) {$s_0$};
        \node[nonfinal] (s1) at (-0.5,-0.64) {$s_1$};
        \node[nonfinal] (s2) at (0.5,-0.64) {$s_2$};
        \node[final] (s3) at (-0.5,-1.28) {$s_3$};
        \node[nonfinal] (s4) at (0.5,-1.28) {$s_4$};
        
        \draw[-latex'] (0,0.5) -- (s0);
        
        \path[-latex']
        (s0) edge node[left] {$a$} (s1)
        (s0) edge node[right] {$a$} (s2)
        (s1) edge[loop left] node[above] {$a$} ()
        (s1) edge node[left] {$b$} (s3)
        (s2) edge node[right] {$a$} (s4)
        (s4) edge node[below] {$b$} (s3);

        \node at (-0.9,0) {$\nfa_4$};
        
      \end{scope}
       \begin{scope}[xshift =2.2cm,yshift=-3.2cm]
      
        \node[nonfinal] (s0) at (0,0) {$s_0$};
        \node[nonfinal] (s1) at (-0.5,-0.64) {$s_1$};
        \node[nonfinal] (s2) at (0.5,-0.64) {$s_2$};
        \node[final] (s3) at (-0.5,-1.28) {$s_3$};
        \node[nonfinal] (s4) at (0.5,-1.28) {$s_4$};
        \node[nonfinal] (s5) at (0.5,-1.92) {$s_5$};
        \draw[-latex'] (0,0.5) -- (s0);
        
        \path[-latex']
        (s0) edge node[left] {$a$} (s1)
        (s0) edge node[right] {$a$} (s2)
        (s1) edge[loop left] node[above] {$a$} ()
        (s1) edge node[left] {$b$} (s3)
        (s2) edge node[right] {$a$} (s4)
        (s4) edge node[below] {$b$} (s3)
        (s4) edge node[right] {$a$} (s5);

        \node at (-0.9,0) {$\nfa_5$};
        
      \end{scope}

      \begin{scope}[xshift =4.1cm,yshift=-3.2cm]
      
        \node[nonfinal] (s0) at (0,0) {$s_0$};
        \node[nonfinal] (s1) at (-0.5,-0.64) {$s_1$};
        \node[nonfinal] (s2) at (0.5,-0.64) {$s_2$};
        \node[final] (s3) at (-0.5,-1.28) {$s_3$};
        \node[nonfinal] (s4) at (0.5,-1.28) {$s_4$};
        \draw[-latex'] (0,0.5) -- (s0);
        
        \path[-latex']
        (s0) edge node[left] {$a$} (s1)
        (s0) edge node[right] {$a$} (s2)
        (s1) edge[loop right] node[above] {$a$} ()
        (s1) edge node[left] {$b$} (s3)
        (s2) edge[bend right=12] node[right,xshift=1] {$a$} (s4)
        (s4) edge[bend right =12] node[left,xshift=-1] {$a$} (s2)
        (s4) edge node[below] {$b$} (s3);

        \node at (-0.9,0) {$\nfa_6$};
        
      \end{scope}
      \begin{scope}[xshift =6.6cm,yshift=-3.2cm]
      
        \node[nonfinal] (s0) at (0,0) {$s_0$};
        \node[final] (s1) at (-0.5,-0.64) {$s_1$};
        \node[nonfinal] (s2) at (0.5,-0.64) {$s_2$};
        \node[final] (s3) at (-0.5,-1.28) {$s_3$};
        \node[nonfinal] (s4) at (0.5,-1.28) {$s_4$};
        \node[nonfinal] (s5) at (-1.14,-1.28) {$s_5$};
        \draw[-latex'] (0,0.5) -- (s0);
        
        \path[-latex']
        (s0) edge node[left] {$a$} (s1)
        (s0) edge node[right] {$a$} (s2)
        (s1) edge[loop left] node[above] {$a$} ()
        (s1) edge node[left] {$c$} (s3)
        (s2) edge node[right] {$a$} (s4)
        (s4) edge node[below] {$c$} (s3)
        (s1) edge node[left] {$b$} (s5);

        \node at (-0.9,0) {$\nfa_7$};
        
      \end{scope}

      \begin{scope}[xshift=0cm,yshift=-5.5cm]
        \node at (0,0) {$aa^*b$};
      \end{scope}
      \begin{scope}[xshift=2.2cm,yshift=-5.5cm]
        \node at (0,0) {$ab+aab$};
      \end{scope}
      \begin{scope}[xshift=4.1cm,yshift=-5.5cm]
        \node at (0,0) {$aa^*b$};
      \end{scope}
      \begin{scope}[xshift=6.3cm,yshift=-5.5cm]
        \node at (0,0) {$aa^*(aa+c)$};
      \end{scope}

      
\end{tikzpicture}
    \caption{Test benchmarks. The respective \Ptwo-languages are reported below each one of them.}
    \label{fig:small}
\end{figure}

We have tested our tool with the NFA in Fig~\ref{fig:small} and out running example in Fig.~\ref{fig:nfa} with the aim to exercise the different situations expected in the generation of $\nfa_\Ptwo$.

Besides we report the actual numeric outcomes of Figures~\ref{fig:arm2d2-runtime-memory} and~\ref{fig:grid-runtime-memory} in Tables~\ref{tab:exp-arm2d2} and~\ref{tab:exp-grid}, respectively.

\suppressfloats[t]

\begin{table*}[t]
  \begin{minipage}[t]{\dimexpr(\textwidth-\columnsep)/2\relax}
    \vspace{0pt}
    \centering\scriptsize%
    \setlength{\tabcolsep}{3pt}
    \resizebox{\columnwidth}{!}{
    
    \begin{tabular}{|c|c|c|c|c|c|c|c|c|c|}
        \hline
        \multirow{2}{*}{model} & \multicolumn{2}{c|}{$\nfa$} & \multicolumn{2}{c|}{$\dfa_{\Pone}$} & \multicolumn{2}{c|}{$\nfa_{\Ptwo}$} & runtime & memory \\
        \cline{2-9}
        & \#states & \#trans & \#states & \#trans & \#states & \#trans & (in sec.) & (in MB) \\
        \hline
        $30^\circ\,{\pm}10^\circ$ (ii) (d) & 475 & 5084 & 6732 & 31282 & 641964 & 7229250 & 3 & 54.61\\
        \hline
        $30^\circ\,{\pm}10^\circ$ (ii) (b) & 475 & 4996 & 6732 & 26594 & 641964 & 7183314 & 2.1 & 51.44\\
        \hline
        $30^\circ\,{\pm}10^\circ$ (ii) (l) & 475 & 5084 & 6732 & 26928 & 641964 & 7229250 & 2.2 & 51.5\\
        \hline
        $30^\circ\,{\pm}10^\circ$ (i) (d) & 475 & 5084 & 78 & 227 & 1332 & 8343 & 0.4 & 50.2\\
        \hline
        $30^\circ\,{\pm}10^\circ$ (i) (b) & 475 & 4996 & 78 & 191 & 1332 & 8271 & 0.2 & 50.2\\
        \hline
        $30^\circ\,{\pm}10^\circ$ (i) (l) & 475 & 5084 & 78 & 195 & 1332 & 8343 & 0.2 & 50.2\\
        \hline
        $15^\circ\,{\pm}5^\circ$ (ii) (d) & 1813 & 20552 & 33840 & 150006 & 11294640 & 132776658 & 90.1 & 193.18\\
        \hline
        $15^\circ\,{\pm}5^\circ$ (ii) (b) & 1813 & 20380 & 33840 & 134598 & 11294640 & 132487650 & 48.1 & 137.24\\
        \hline
        $15^\circ\,{\pm}5^\circ$ (ii) (l) & 1813 & 20552 & 33840 & 135360 & 11294640 & 132776658 & 50.7 & 139.85\\
        \hline
        $15^\circ\,{\pm}5^\circ$ (i) (d) & 1813 & 20552 & 396 & 1158 & 19764 & 141858 & 20.9 & 84.09\\
        \hline
        $15^\circ\,{\pm}5^\circ$ (i) (b) & 1813 & 20380 & 396 & 1050 & 19764 & 141534 & 10.9 & 83.01\\
        \hline
        $15^\circ\,{\pm}5^\circ$ (i) (l) & 1813 & 20552 & 396 & 1056 & 19764 & 141858 & 11.6 & 81.47\\
        \hline
        $12^\circ\,{\pm}4^\circ$ (ii) (d) & 2806 & 32174 & 184325 & 797980 & 103555800 & 1226874246 & 823.3 & 1077.91\\
        \hline
        $12^\circ\,{\pm}4^\circ$ (ii) (b) & 2806 & 31960 & 184325 & 735560 & 103555800 & 1225383726 & 592.1 & 666.84\\
        \hline
        $12^\circ\,{\pm}4^\circ$ (ii) (l) & 2806 & 32174 & 184325 & 737300 & 103555800 & 1226874246 & 531.4 & 667.92\\
        \hline
        $12^\circ\,{\pm}4^\circ$ (i) (d) & 2806 & 32174 & 954 & 2557 & 42336 & 281840 & 227.8 & 266\\
        \hline
        $12^\circ\,{\pm}4^\circ$ (i) (b) & 2806 & 31960 & 954 & 2381 & 42336 & 281488 & 120.5 & 246.58\\
        \hline
        $12^\circ\,{\pm}4^\circ$ (i) (l) & 2806 & 32174 & 954 & 2385 & 42336 & 281840 & 121.8 & 248.23\\
        \hline
        $9^\circ\,{\pm}3^\circ$ (ii) (d) & 4941 & 57304 & 232140 & 993918 & 208788000 & 2485250010 & 2455.7 & 2240.78\\
        \hline
        $9^\circ\,{\pm}3^\circ$ (ii) (b) & 4941 & 57020 & 232140 & 926558 & 208788000 & 2483172810 & 1518.3 & 1972.62\\
        \hline
        $9^\circ\,{\pm}3^\circ$ (ii) (l) & 4941 & 57304 & 232140 & 928560 & 208788000 & 2485250010 & 1542.5 & 1971.88\\
        \hline
        $9^\circ\,{\pm}3^\circ$ (i) (d) & 4941 & 57304 & 2720 & 9304 & 372000 & 3324720 & 612.9 & 1023.78\\
        \hline
        $9^\circ\,{\pm}3^\circ$ (i) (b) & 4941 & 57020 & 2720 & 8824 & 372000 & 3322320 & 336.4 & 1015.91\\
        \hline
        $9^\circ\,{\pm}3^\circ$ (i) (l) & 4941 & 57304 & 2720 & 8840 & 372000 & 3324720 & 341.8 & 923.77\\
        \hline
    \end{tabular}
    }
    \caption{Experimental results for different Arm2D2 configurations.}
    \label{tab:exp-arm2d2}
  \end{minipage}\hfill
  \begin{minipage}[t]{\dimexpr(\textwidth-\columnsep)/2\relax}
    \vspace{0pt}
    \centering\scriptsize%
    \setlength{\tabcolsep}{3pt}
    \resizebox{\columnwidth}{!}{
    \begin{tabular}{|c|c|c|c|c|c|c|c|c|c|c|c|}
    \hline
     \multirow{2}{*}{model} & plan & \multirow{2}{*}{run} & \multicolumn{2}{c|}{$\nfa$} & \multicolumn{2}{c|}{$\dfa_{\Pone}$} & \multicolumn{2}{c|}{$\nfa_{\Ptwo}$} & runtime & memory \\
     \cline{4-9}
      & found & & \#states & \#trans & \#states & \#trans & \#states & \#trans & (in sec.) & (in MB) \\
     \hline
        \multirow{6}{*}{\rotatebox[origin=c]{90}{$5^2/5\ AB$}} & \multirow{3}{*}{Yes} & min & 14 & 34 & 30 & 56 & 15 & 21 & $\approx 0$ & 38.98\\
        \cline{3-11}
        & & max & 20 & 56 & 168 & 334 & 480 & 1186 & $\approx 0$ & 39.12\\
        \cline{3-11}
        & & avg & 18 & 46 & 72 & 141 & 143 & 332 & $\approx 0$ & 39.07\\
        \cline{2-11}
        & \multirow{3}{*}{No} & min & 1 & 0 & 1 & 0 & 1 & 0 & $\approx 0$ & 38.97\\
        \cline{3-11}
        & & max & 20 & 56 & 127 & 246 & 1 & 0 & $\approx 0$ & 39.11\\
        \cline{3-11}
        & & avg & 17 & 43 & 57 & 109 & 1 & 0 & $\approx 0$ & 39.08\\
        \hline
        \multirow{6}{*}{\rotatebox[origin=c]{90}{$10^2/20\ AB$}} & \multirow{3}{*}{Yes} & min & 35 & 88 & 311 & 619 & 47 & 89 & $\approx 0$ & 49.17\\
        \cline{3-11}
        & & max & 80 & 232 & 20598 & 41191 & 322715 & 888625 & 0.9 & 62.58\\
        \cline{3-11}
        & & avg & 67.88 & 196 & 5697 & 11389 & 38209 & 108736 & 0.2 & 58.79\\
        \cline{2-11}
        & \multirow{3}{*}{No} & min & 13 & 30 & 32 & 61 & 1 & 0 & $\approx 0$ & 42.14\\
        \cline{3-11}
        & & max & 80 & 236 & 16928 & 33842 & 1 & 0 & 0.4 & 57.47\\
        \cline{3-11}
        & & avg & 69 & 198 & 4521 & 9026 & 1 & 0 & 0.1 & 52.34\\
        \hline

        \multirow{6}{*}{\rotatebox[origin=c]{90}{$15^2/30\ AB$}} & \multirow{3}{*}{Yes} & min & 148 & 464 & 18281 & 36555 & 92 & 152 & 0.9 & 144.28\\
        \cline{3-11}
        & & max & 195 & 634 & 903310 & 1806614 & 14590741 & 45122152 & 79.6 & 989.23\\
        \cline{3-11}
        & & avg & 176 & 568 & 173137 & 346270 & 2365104 & 7589062 & 16 & 257.33\\
        \cline{2-11}
        & \multirow{3}{*}{No} & min & 1 & 0 & 1 & 0 & 1 & 0 & $\approx 0$ & 125.98\\
        \cline{3-11}
        & & max & 194 & 644 & 366598 & 733145 & 1 & 0 & 25.4 & 450.41\\
        \cline{3-11}
        & & avg & 172 & 559 & 95177 & 190315 & 1 & 0 & 6.1 & 191.23\\
        \hline

        \multirow{6}{*}{\rotatebox[origin=c]{90}{$20^2/40\ AB$}} & \multirow{3}{*}{Yes} & min & 272 & 918 & 328536 & 657069 & 139 & 233 & 42.1 & 404.85\\
        \cline{3-11}
        & & max & 360 & 1232 & 5096906 & 10193808 & 442498428 & 1534011477 & 1532 & 5648.5\\
        \cline{3-11}
        & & avg & 337 & 1152 & 1626336 & 3252669 & 49075929 & 167918342 & 335 & 1841.82\\
        \cline{2-11}
        & \multirow{3}{*}{No} & min & 1 & 0 & 1 & 0 & 1 & 0 & $\approx 0$ & 395.01\\
        \cline{3-11}
        & & max & 360 & 1246 & 2802999 & 5605990 & 1 & 0 & 401.3 & 3234.36\\
        \cline{3-11}
        & & avg & 328 & 1125 & 1107850 & 2215659 & 1 & 0 & 135 & 1296.76\\
        \hline

        \multirow{6}{*}{\rotatebox[origin=c]{90}{$5^2/5\ ABS$}} & \multirow{3}{*}{Yes} & min & 16 & 52 & 69 & 197 & 217 & 781 & $\approx 0$ & 39.43\\
        \cline{3-11}
        & & max & 20 & 71 & 335 & 994 & 1438 & 5070 & $\approx 0$ & 39.51\\
        \cline{3-11}
        & & avg & 20 & 62 & 206 & 606 & 851 & 2892 & $\approx 0$ & 39.51\\
        \cline{2-11}
        & \multirow{3}{*}{No} & min & 1 & 0 & 1 & 0 & 1 & 0 & $\approx 0$ & 39.51\\
        \cline{3-11}
        & & max & 19 & 66 & 221 & 649 & 1 & 0 & $\approx 0$ & 39.78\\
        \cline{3-11}
        & & avg & 9 & 29 & 64 & 186 & 1 & 0 & $\approx 0$ & 39.68\\
        \hline
        
        \multirow{6}{*}{\rotatebox[origin=c]{90}{$10^2/20\ ABS$}} & \multirow{3}{*}{Yes} & min & 69 & 254 & 61048 & 183115 & 966251 & 4080040 & 2.7 & 325.05\\
        \cline{3-11}
        & & max & 80 & 304 & 6026220 & 18078590 & 108448207 & 416839418 & 401.7 & 7301.46\\
        \cline{3-11}
        & & avg & 79 & 285 & 1724118 & 5172282 & 30620057 & 120096761 & 104 & 2090.88\\
        \cline{2-11}
        & \multirow{3}{*}{No} & min & 1 & 0 & 1 & 0 & 1 & 0 & $\approx 0$ & 352.89\\
        \cline{3-11}
        & & max & 79 & 300 & 1979768 & 5939273 & 1 & 0 & 53.5 & 2121.54\\
        \cline{3-11}
        & & avg & 39 & 141 & 383827 & 1151450 & 1 & 0 & 9.9 & 778.06\\
        \hline
    \end{tabular}
    }
    \caption{Experimental results for \rbot with grid size $n^2$ for $n\in\{5,10,15,20\}$ and obstacle count $m$ for $m\in\{5, 20, 30, 40\}$, considering a (uniformly) random obstacle placement.}
    \label{tab:exp-grid}
  \end{minipage}
\end{table*}

\end{document}